\documentclass[10pt,twocolumn]{article}
\usepackage[margin=1in]{geometry}
\usepackage{fontspec}
\usepackage[hyphens]{url}
\usepackage{graphicx}
\usepackage{natbib}
\usepackage{caption}
\usepackage[table]{xcolor}
\usepackage{float}
\usepackage{placeins}
\usepackage[hidelinks]{hyperref}
\usepackage{amsmath}
\usepackage{amssymb}
\usepackage{booktabs}
\usepackage{array}
\usepackage{pifont}
\definecolor{CGBlue}{HTML}{2F6FA3}
\definecolor{CGOrange}{HTML}{B65A1E}
\definecolor{cgRed}{HTML}{EA6B66}
\definecolor{cgGreen}{HTML}{67AB9F}
\newcommand{\cgcheck}{\textcolor{green!55!black}{\ding{51}}}
\newcommand{\cgcross}{\textcolor{red!75!black}{\ding{55}}}

\title{When Conditions Change: Measuring Target-Set Robustness in Visual Grounding}
\author{
    Liting Luo\textsuperscript{1}\thanks{Both authors contributed equally to this work.},
    Jing Yuan\textsuperscript{2}\footnotemark[1],
    Zemin Liu\textsuperscript{3}\thanks{Corresponding author.}\\
    \textsuperscript{\rm 1}Technical University of Munich, Germany\\
    \textsuperscript{\rm 2}Ludwig-Maximilians-Universit\"at M\"unchen, Germany\\
    \textsuperscript{\rm 3}Zhejiang University, China\\
    \texttt{liting.luo@tum.de}, \texttt{Jing.Yuan@campus.lmu.de},\\
    \texttt{liu.zemin@zju.edu.cn}
}
\date{}

\begin{document}
\maketitle

\begin{abstract}
Visual grounding is a key capability because it connects linguistic instructions to the specific image regions on which downstream reasoning and action depend. However, existing systems are commonly evaluated on independent image--query pairs, which can hide whether they actually follow the complete visual and linguistic conditions that determine a referent and update their predictions when those conditions change. Therefore, we introduce \textbf{CounterGround}, a benchmark for measuring target-set robustness under matched image-side and query-side interventions. Specifically, CounterGround contains 13,760 cases across Attribute, Quantity, Disambiguation, Spatial, and Language tasks, with a 1,024-case Test split organized into 303 complete source families that require preservation, rebinding, cardinality changes, or empty outputs. Unfortunately, across 13 external systems, five-task macro accuracy drops on average from 60.00\% on positive cases to 42.43\% on counterfactual cases (a 17.57-percentage-point gap), revealing substantial target-set inconsistency. 
In this paper, we further study a controlled mitigation by adapting Qwen3-VL-8B with condition-focused supervision on the 7,207-case Train split. Our adapted model reaches 79.78\% positive accuracy, 66.05\% counterfactual accuracy, and improves macro Family ACC from 30.32\% to 52.15\% over the backbone. These results show that conventional localization accuracy can overstate grounding reliability and that matched-family evaluation, together with targeted reasoning supervision, provides a practical foundation for more evidence-sensitive visual grounding.
\end{abstract}
\noindent\textbf{Project page, code, and datasets:}\\
\href{https://github.com/LitingLuo/CounterGround}{\textcolor[HTML]{E64680}{https://github.com/LitingLuo/CounterGround}}
\begin{figure}[H]
    \centering
    \includegraphics[width=\columnwidth]{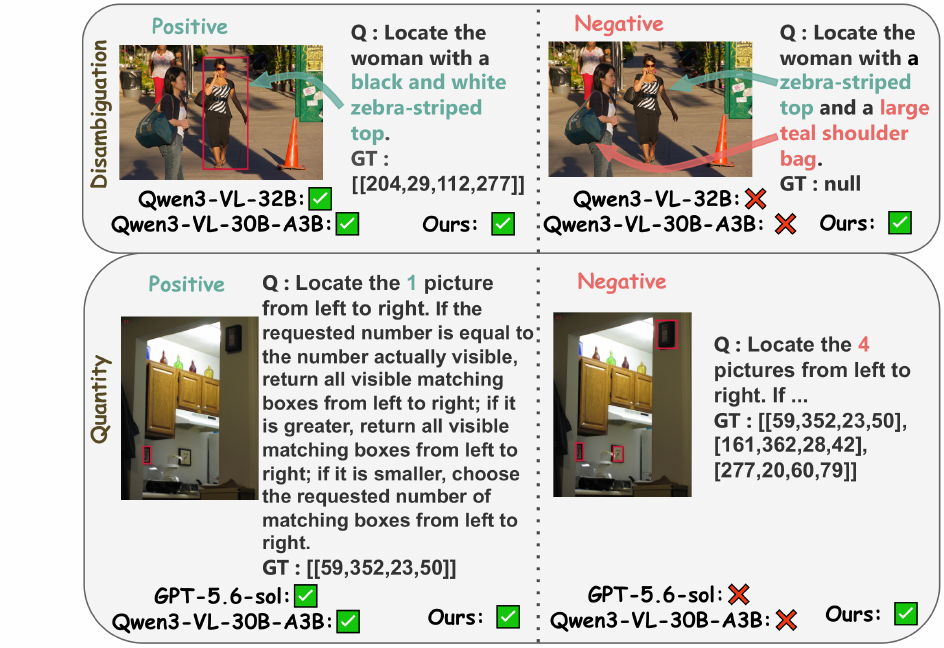}
    \caption{Representative matched positive reference and counterfactual challenge
    cases for Disambiguation and Quantity. The interventions require an empty
    output and a change in output cardinality, respectively.}
    \label{fig:case_examples}
\end{figure}
\section{Introduction}

Visual grounding connects linguistic expressions to the image regions they denote, providing a spatial interface for embodied agents, multimodal assistants, and other vision-language systems \citep{kazemzadeh2014referitgame,deng2021transvg,kamath2021mdetr,li2022glip,peng2023kosmos2,chen2023shikra} 
Reliable grounding requires more than recognizing a plausible object category: a model must follow the complete visual and linguistic conditions that identify the intended referent \citep{mao2016generation,yu2016modeling,kim2022flexible,he2023grec} 
Ignoring an attribute, numerical constraint, relation, negation, or language variation can redirect an otherwise well-localized prediction to the wrong object set \citep{li2026groundingme,alhamoud2025negbench,lombardo2026anisotropy}.
Figure~\ref{fig:case_examples} illustrates representative response transitions under matched interventions.

Two common visual-grounding paradigms are grounding-specific architectures, which learn fine-grained region-text alignment and directly predict bounding boxes, and grounded multimodal large language models, which generate coordinates as part of an instruction-following response
\citep{deng2021transvg,kamath2021mdetr,li2022glip,liu2023groundingdino,peng2023kosmos2,chen2023shikra,you2024ferret,li2024groundinggpt}.
Despite substantial progress, standard evaluations still score image-query pairs independently, so a correct prediction does not establish that the model used the distinguishing evidence or will update its complete output when that evidence changes.

\begin{figure}[t]
    \centering
    \includegraphics[width=\columnwidth]{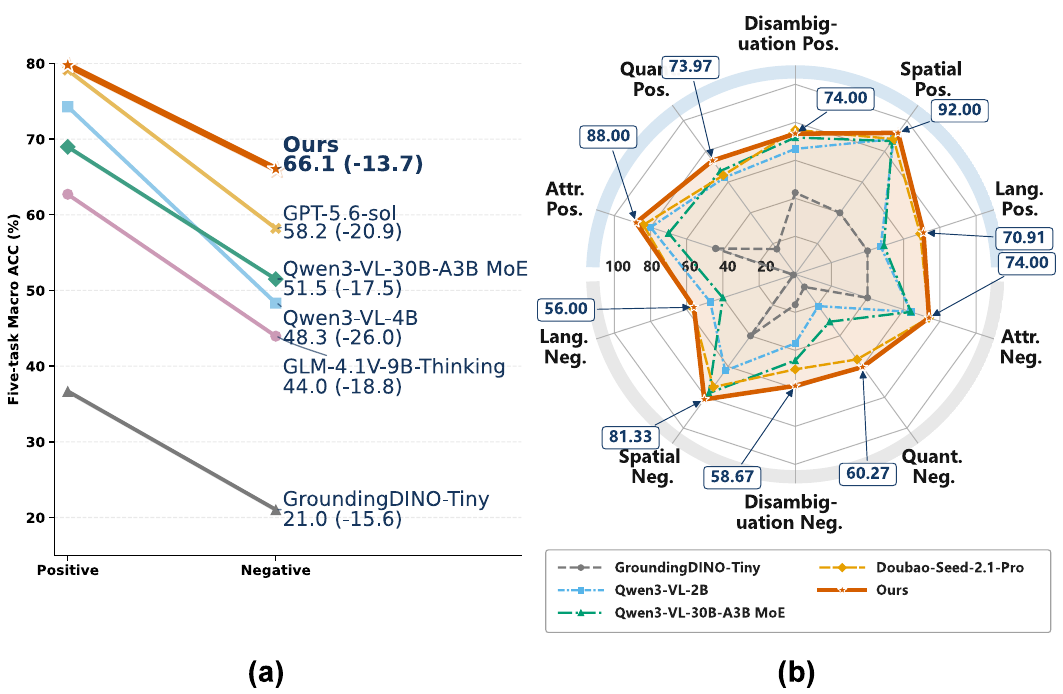}
        \caption{
    Task-macro accuracy on positive reference and counterfactual challenge
    cases.
    Panel (a) shows the aggregate positive-to-counterfactual change for
    representative systems; panel (b) reports task-wise positive and
    counterfactual accuracy for selected systems.
    }
    \label{fig:performance_drop}
\end{figure}

Independent case-level scoring can obscure inconsistent responses to changed conditions.
Using controlled, matched changes to either the image or the query, we evaluate open-weight MLLMs, grounding-specific systems, and proprietary models.
As shown in Figure~\ref{fig:performance_drop}, \textbf{counterfactual challenges reduce five-task macro accuracy} for all 13 external systems, yielding a substantial decrease on average.
These failures extend beyond invalid-expression rejection: models may retain the old referent, return the wrong number or order of boxes, or suppress a valid target set.
Conventional localization accuracy can therefore overestimate whether a model follows the complete grounding condition.

Previous studies have evaluated visual grounding in challenging settings, including unanswerable queries, multiple targets, fine-grained details, spatial relations, and counterfactual cases. However, most evaluate cases independently or compare only a few variants, leaving model consistency under matched visual or linguistic changes insufficiently studied.

To address this gap, we introduce \text{CounterGround}, a family-based benchmark comprising a controlled intervention dataset and a strict consistency evaluation. We construct matched families by changing one decisive visual or linguistic condition while keeping the remaining context fixed. Depending on the intervention, the correct boxes may stay the same, switch to another object, change in number or order, or become empty. We evaluate both individual cases and complete families using Family ACC, which requires every matched variant in a family to be predicted correctly. Experiments across diverse grounding systems reveal substantial inconsistencies that are obscured by conventional case-level accuracy.

Beyond diagnosis, we investigate condition-focused reasoning supervision as a controlled mitigation.
We adapt Qwen3-VL-8B-Instruct with standard LoRA \citep{hu2022lora} on the 7,207-case Train split while keeping the backbone architecture, localization output space, and evaluation protocol unchanged; the resulting model reaches $72.92\%$ five-task macro ACC and obtains the highest Family ACC on four visual tasks.
Our contributions are:
\begin{itemize}
    \item We formulate visual-grounding robustness through the target-set changes required by matched interventions, including keeping the same target, switching to another target, changing the number of boxes, evaluating ordered outputs where required, and returning no box.

    \item We introduce \textsc{CounterGround}, a 13,760-case benchmark whose 1,024-case Test split contains 303 complete source families across five visual and linguistic intervention tasks.

    \item We evaluate 13 external systems and show that counterfactual challenges reduce accuracy across open-weight MLLMs, grounding-specific systems, and proprietary models.

    \item We evaluate concise condition-focused LoRA supervision as a mitigation baseline that improves Qwen3-VL-8B on counterfactual cases and strict Family ACC.
\end{itemize}
\section{Related Work}
\label{sec:related_work}

\paragraph{Visual grounding and challenge-oriented evaluation.}
Visual grounding evaluation has expanded from conventional
single-target localization
\citep{kazemzadeh2014referitgame,plummer2015flickr30k,
mao2016generation,yu2016modeling}
to generalized protocols supporting unanswerable expressions and
zero-, single-, or multi-target outputs
\citep{kim2022flexible,schulter2023omnilabel,
liu2023gres,he2023grec}.
Challenge-oriented benchmarks further stress flexible expressions,
long descriptions, fine-grained disambiguation, spatial reasoning,
limited visibility, rejection, cross-image contexts, and negation
\citep{xie2023described,chen2024refl4,liu2024finecops,li2026groundingme,
xu2025mcbench,alhamoud2025negbench}.
These works broaden the scope of grounding evaluation and expose
failures beyond simple category matching. However, they primarily
score individual cases or predefined challenge categories
independently. A correct prediction therefore does not establish that
the model follows every decisive condition or updates its complete
target set consistently across matched variants of the same source.

\paragraph{Controlled counterfactual grounding.}
Controlled counterfactual evaluations more directly manipulate the
evidence that determines a referent. C-REC changes fine-grained
linguistic attributes under fixed visual evidence
\citep{yu2024counterfactual}. GroundingME collects difficult and
ungroundable cases involving discrimination, spatial reasoning,
limited visibility, and rejection
\citep{li2026groundingme}. HALLUSEGBENCH evaluates factual and
counterfactual image--query configurations at mask level, focusing on
segmentation hallucination and abstention
\citep{li2026counterfactual}. Controlled caption perturbations instead
modify linguistic conditions and inspect the resulting single-box
predictions
\citep{lombardo2026anisotropy}.
These protocols test responses to controlled changes, but evaluate isolated cases, matched pairs, or a fixed set of configurations. They do not jointly evaluate multi-target
preservation, rebinding, cardinality changes, task-specific ordering, and empty
outputs across a complete matched family.

\begin{table}[t]
    \centering
    \small
    \setlength{\tabcolsep}{2pt}

    \begin{tabular*}{\columnwidth}{
        @{\extracolsep{\fill}}
        llcccccc
        @{}
    }
        \toprule
        Work & Unit & I & Q & M & O & E & F \\
        \midrule

        C-REC
        & Case
        & \cgcross
        & \cgcheck
        & \cgcross
        & \cgcross
        & \cgcheck
        & \cgcross \\

        GroundingME
        & Case
        & \cgcross
        & \cgcross
        & \cgcross
        & \cgcross
        & \cgcheck
        & \cgcross \\

        HALLUSEGBENCH
        & 4 cfgs.
        & \cgcheck
        & \cgcheck
        & \cgcross
        & \cgcross
        & \cgcheck
        & \cgcross \\

        Controlled Pert.
        & Pair
        & \cgcross
        & \cgcheck
        & \cgcross
        & \cgcross
        & \cgcross
        & \cgcross \\

        \textbf{CounterGround}
        & \textbf{Family}
        & \cgcheck
        & \cgcheck
        & \cgcheck
        & \cgcheck
        & \cgcheck
        & \cgcheck \\

        \bottomrule
    \end{tabular*}

    \caption{Representative protocol comparison. I/Q: image/query intervention;
    M/O/E/F: multi-target, task-required ordering, empty/rejection, and family-level
    evaluation. Sources: C-REC~\citep{yu2024counterfactual}, GroundingME~\citep{li2026groundingme}, HALLUSEGBENCH~\citep{li2026counterfactual}, and Controlled Text Perturbations~\citep{lombardo2026anisotropy}, abbreviated as Controlled Pert.}
    \label{tab:protocol_comparison}
\end{table}

Table~\ref{tab:protocol_comparison} summarizes representative grounding protocols. Contrast sets \citep{gardner2020contrast} assess consistency under local perturbations. CounterGround measures structured target-set transitions in grounding across matched image- and query-side interventions, with possibly empty multi-box outputs and strict Family ACC; ordered outputs are evaluated where required by the task, alongside preservation, rebinding, cardinality, and empty-set transitions throughout a source family.
\section{CounterGround Benchmark}
\label{sec:benchmark}

\subsection{Problem and Family Formulation}
\label{sec:family_formulation}

A grounding case is a tuple
$c=(I,q,\mathbf{B},y)$, where $I$ is an image, $q$ is a
query, $\mathbf{B}=(b_1,\ldots,b_n)$ is an ordered target-box
list that may be empty, and $y\in\{+,-\}$ denotes the positive
or negative role. The role label $y$ describes a case's
position within a controlled family rather than its
answerability: positive cases serve as reference conditions
and negative cases as challenge conditions, while
answerability is encoded independently by whether
$\mathbf{B}$ is empty.

Cases derived from the same source sample \(s\) form a family:
\begin{equation}
    \mathcal{F}_s
    =
    \mathcal{C}_s^{+}
    \cup
    \mathcal{C}_s^{-},
    \qquad
    \mathcal{C}_s^{+}\neq\emptyset,
    \quad
    \mathcal{C}_s^{-}\neq\emptyset.
    \label{eq:family}
\end{equation}
Here, \(\mathcal{F}_s\) denotes the family derived from \(s\), while
\(\mathcal{C}_s^{+}\) and \(\mathcal{C}_s^{-}\) denote its positive
reference cases and negative challenge cases, respectively.

Given $I$ and $q$, a model predicts an ordered target-box list
$\hat{\mathbf{B}}$. A valid bounding box must contain four parseable finite numeric coordinates. At an IoU threshold of $0.5$, a non-empty
case is correct only if
$|\hat{\mathbf{B}}|=|\mathbf{B}|$ and every predicted box
matches its corresponding target in the specified order.
An empty case is correct only when the normalized model response matches a predefined explicit empty-output form and contains no parseable coordinate tuple.
This criterion evaluates the complete requested output,
including localization, cardinality, task-required ordering, and empty-output
behavior.

Let $c_i\in\{0,1\}$ indicate whether case $i$ is correct under
this criterion, and let $\mathcal{F}_t$ denote the source
families in task $t$. Strict Family ACC is
\begin{equation}
   \textstyle \operatorname{FamACC}_t
    =
    \frac{100}{|\mathcal{F}_t|}
    \sum_{f\in\mathcal{F}_t}
    \prod_{i\in f} c_i.
    \label{eq:family_acc}
\end{equation}
The product counts a family as correct only when every
controlled member is predicted correctly. Case-level ACC,
task-macro averaging, and task-specific supplementary metrics
are described in Section~\ref{sec:experiments}.

\subsection{Data Sources and Construction Pipeline}

Our source selection follows two requirements: structured object-level
annotations for controlled visual interventions and diverse natural
images for language variation. Accordingly, we use GQA for Attribute,
Quantity, Disambiguation, and Spatial, and MS COCO for Language.

GQA \citep{hudson2019gqa} provides localized object, attribute, and relation annotations
that support object-level candidate selection and controlled family
construction. We use the released GQA scene graphs to build per-image candidate pools and remove amorphous or unbounded categories, such as sky
and background, whose spatial extents cannot be reliably represented
by bounding boxes. Attribute and Quantity use these candidate pools for candidate selection and target enumeration. For Disambiguation and Spatial, we retain the GQA images and object
boxes but construct the distinguishing conditions from the visual content
rather than restricting them to the predefined relation labels.

For Language, we sample diverse natural images from MS COCO \citep{lin2014microsoft} to evaluate
linguistic variation under fixed visual evidence. We reuse only the
images; we newly annotate the target categories, bounding boxes, and multilingual
queries for CounterGround.

\begin{figure}[t]
    \centering
    \includegraphics[width=\columnwidth]{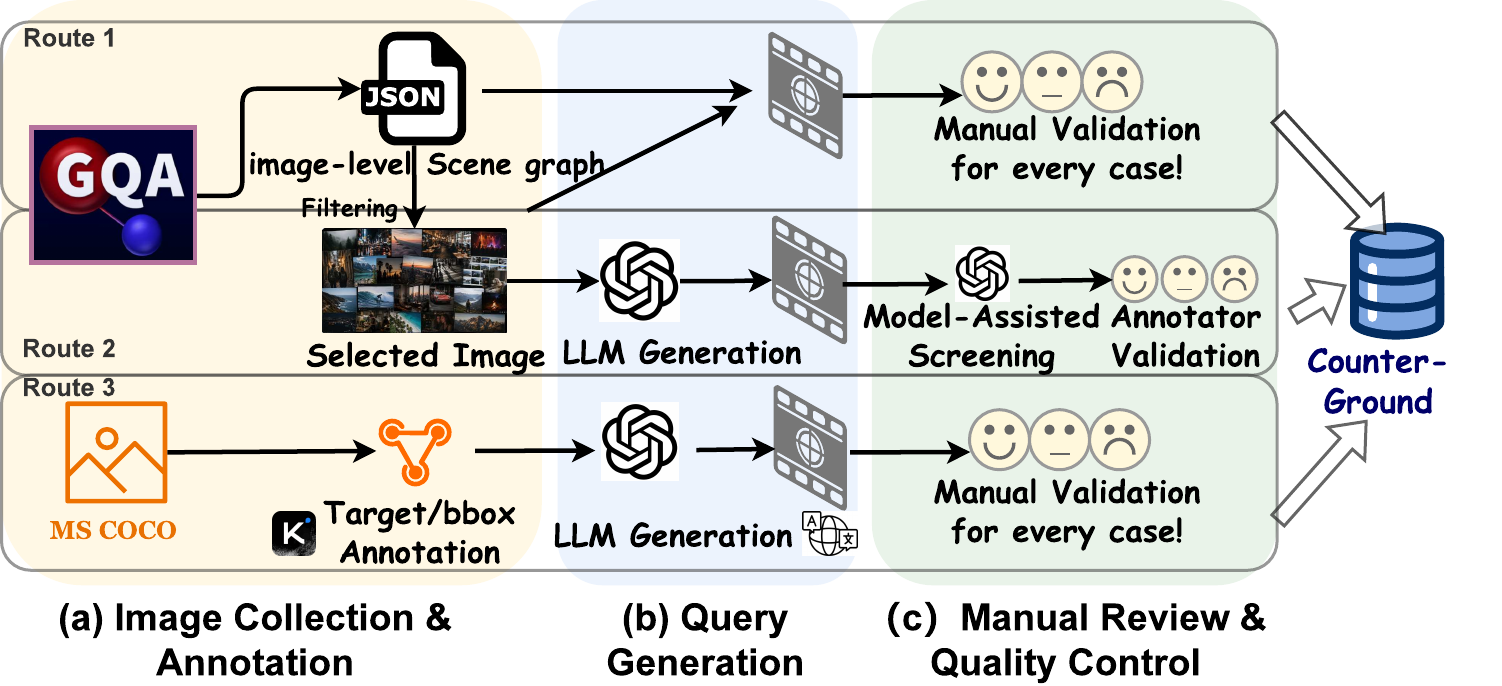}
    \caption{Overview of the CounterGround construction pipeline. Routes 1
and 2 construct Attribute and Quantity, and Disambiguation and Spatial, from GQA, while Route 3 constructs Language from MS COCO.
All routes contain three stages: source collection and target annotation, constrained task-specific family generation, and layered quality control. Generation models propose edits, queries, or candidate boxes, whereas automatic checks and human validation determine final case retention and labels.}
    \label{fig:construction_pipeline}
\end{figure}

Figure~\ref{fig:construction_pipeline} shows three construction routes. GQA supports Attribute and Quantity through scene graphs and Disambiguation and Spatial through images and object boxes. Language uses COCO images. GPT-5.4~\cite{openai2026gpt54} generates and screens queries, Kimi K3~\cite{kimi3} proposes initial Language boxes, and OpenAI's GPT Image 2~\cite{openai2026gptimage2} produces Attribute edits. Automatic checks and human review determine the retained cases and labels.

\subsection{Task-Specific Family Construction}

\begin{figure*}[t]
    \centering
    \includegraphics[width=0.95\textwidth]{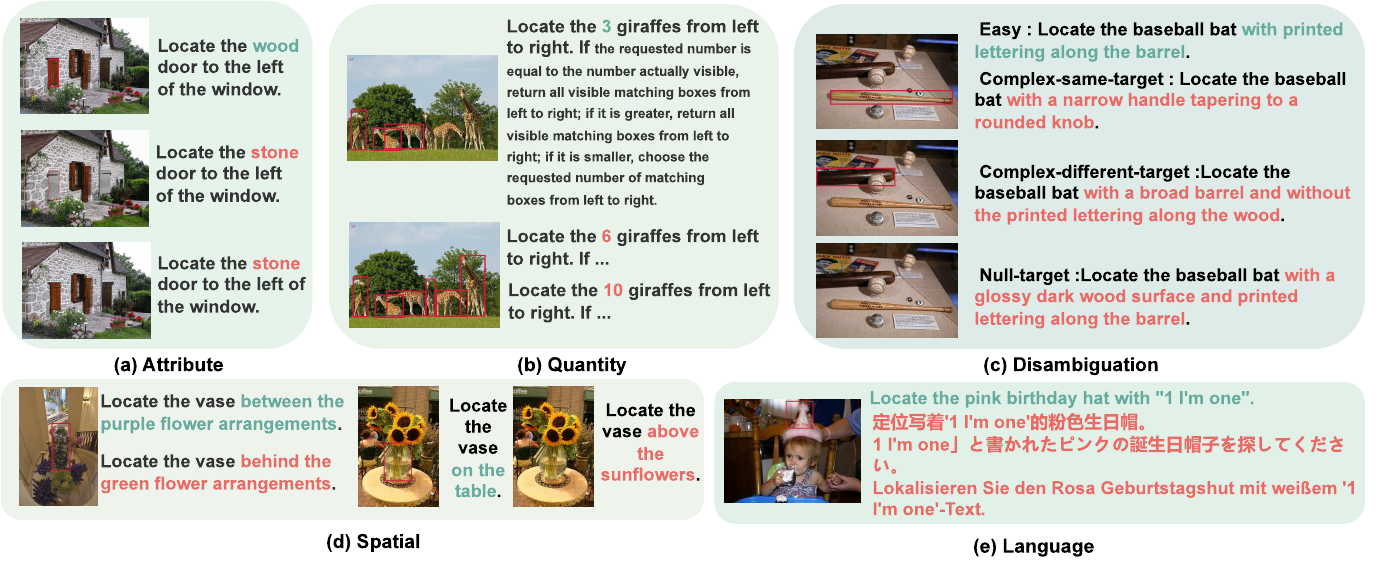}
    \caption{Representative cases illustrating the family types for the five CounterGround tasks.
    Green and red text highlight the
    distinguishing conditions in positive references and negative challenges,
    respectively, while red boxes denote the ground-truth
    targets. Across tasks, the controlled change requires the target set to remain
    unchanged, rebind to another object, change in cardinality, use task-required
    ordering where applicable, or become empty.}
    \label{fig:task_families}
\end{figure*}

For each source sample, we construct a family of positive and negative grounding cases. Each case is annotated with all matching target boxes, or an empty set if no object matches the query. Below, we describe the construction of each task, with representative families shown in Figure~\ref{fig:task_families}.

\paragraph{Attribute.}
Attribute evaluates whether the predicted target follows the visible material specified by the query rather than category-level plausibility. We retain targets whose object category occurs only once in the image, avoiding ambiguity after image editing. Each family pairs an original-image reference with either an edited-image challenge, in which the target material is changed while its identity and scene context are preserved, or a null challenge that pairs the original image with a counterfactual material query. Figure~\ref{fig:task_families}(a) illustrates the two Attribute family types: an edited-image challenge preserves the target box after the material change, whereas a null challenge requires an empty output when the queried material is absent from the reference image. 

\paragraph{Quantity.}
Quantity tests whether a model follows numerical constraints and
the visible evidence when selecting multiple targets. As shown by
the matched count variants in Figure~\ref{fig:task_families}(b), a
request below the visible count should return only the requested
number of instances from left to right, whereas a request equal to
or greater than the visible count should return the complete
visible set. In particular, requesting more objects than are
present must not add boxes beyond the visible instances. For each image, the
scene graph identifies an eligible category with the largest
visible count, and all corresponding boxes are ordered from left
to right. The smaller-count query serves as the positive reference,
while the equal- and larger-count queries form the negative
challenges. Visible target counts range from one to eighteen, with 98.0\%
of families containing at least two instances.

\paragraph{Disambiguation.}
Disambiguation evaluates whether a model binds all query conditions to a single object rather than matching isolated cues across different candidates. We retain images with two to seven visually similar candidates and construct easy, complex-same-target, complex-different-target, and null variants. As shown in Figure~\ref{fig:task_families}(c), the easy and complex-same-target descriptions refer to the same baseball bat using different visual evidence, so the prediction should be preserved. The complex-different-target query changes the decisive conditions and should rebind the prediction to another bat. The null query combines attributes that are individually visible but are not jointly satisfied by any candidate, requiring an empty output.
\paragraph{Spatial.}
Spatial evaluates anchor-conditioned spatial reasoning and sensitivity to minimal changes in spatial relations, rather than reliance on a salient target or a fixed linguistic shortcut.  Each family pairs an easy positive reference with either a hard or a null challenge. Easy queries describe an obvious relation to a salient anchor, while hard queries require reasoning with a less salient anchor or performing a more demanding spatial composition, without relying on the shortcut used by the corresponding easy query. Null queries preserve the target, anchors, and sentence structure of the hard query but alter a single spatial relation so that no target satisfies the resulting description. For example, in Figure~\ref{fig:task_families}(d), the vase is described using the obvious relation “on the table” in the easy query, the unsatisfied relation “above the sunflowers” in the null query, and the more specific relation “behind the green flower” in the hard query.

\paragraph{Language.}
Language evaluates whether a model preserves the same target set under referentially equivalent queries in English, Chinese, German, and Japanese. The English query serves as the reference, while one or more queries in other languages form challenge cases validated for referential equivalence with native-speaker involvement. In Figure~\ref{fig:task_families}(e), all four queries refer to the same pink birthday hat bearing the same printed text; consequently, both target identity and box cardinality should remain unchanged across languages. The queries are generated independently rather than through literal translation.

\subsection{Quality Control}
\label{sec:quality_control}
All cases undergo automatic validation of required fields, image dimensions, box format, case labels, expected cardinality, task-specific uniqueness constraints, and Test-family completeness. Attribute, Quantity, and Language are manually verified in full using a shared checklist covering query–image consistency, target identity, box correctness, case role, and target cardinality; multilingual cases are additionally checked for referential equivalence. Ambiguous examples are cross-checked by the second annotator. Disambiguation and Spatial used separate assisted-generation and LLM-screening passes, followed by a targeted human validation study. Two annotators each sampled and audited 200 complete families from the LLM-screened pool, checking query--image consistency, case roles, target identity and cardinality, box correctness, and within-family consistency. Human review confirmed 195/200 and 196/200 screened families, respectively. Across the 400 audited families, 391 passed human validation, corresponding to a human confirmation rate of 97.75\% (97.8\% after rounding). The remaining nine families were cross-reviewed by both annotators and resolved through consensus adjudication; affected families were corrected before retention or removed from the dataset. Because the annotators audited separate samples, this rate measures human confirmation of the LLM-screened families rather than inter-annotator agreement or full-dataset annotation accuracy.

\subsection{Dataset Composition and Splits}

CounterGround contains 13,760 cases over 3,714 unique images.
Disambiguation constitutes the largest task category (49.71\%),
followed by Quantity (22.70\%), Language (10.86\%), Spatial
(8.78\%), and Attribute (7.95\%). Counting each target label at
most once per image yields 3,786 distinct image--object targets,
with 72 images containing two targets. The targets cover a broad
range of object categories; furniture is the largest category
(14.2\%), and no single category dominates the distribution.
Target-area statistics are summarized in
Table~\ref{tab:target_statistics}, while detailed dataset
composition, category breakdowns, and split statistics are provided in the supplementary material.

We split CounterGround into 7,207 training cases, 5,529 extra
cases, and 1,024 test cases. The Test split is sampled at the
family level and retains all members of each selected family,
resulting in 303 complete families. Train and Test are strictly image-disjoint across all tasks. Extra is an auxiliary split and is not required to be image-disjoint from Test.

\begin{table}[t]
    
    \centering
    \small
    \setlength{\tabcolsep}{5pt}
    \begin{tabular}{lrr}
        \toprule
        Statistic & Count & Share \\
        \midrule
        \multicolumn{3}{l}{\emph{GT-box area (cumulative)}} \\
        Area $\leq 1\%$ & 913 & 15.0\% \\
        Area $\leq 2.5\%$ & 1,820 & 29.8\% \\
        Area $\leq 5\%$ & 2,963 & 48.6\% \\
        Area $\leq 10\%$ & 4,417 & 72.4\% \\
        \bottomrule
    \end{tabular}
    \caption{Target-size statistics. Repeated cases are removed when measuring box area, leaving 6,101 unique GT boxes.}
    \label{tab:target_statistics}
\end{table}
\section{Experiments}
\label{sec:experiments}

\subsection{Experimental Setup}

We use the fixed 7,207-case Train split for controlled fine-tuning experiments, with an approximately balanced positive-to-negative ratio of 3,782 to 3,425 (about 1.10:1). We compare our adapted model (Ours) with 13 baseline systems. The open-weight model group contains Kosmos-2 \citep{peng2023kosmos2}, Gemma-4-12B-IT \citep{gemmateam2026gemma4}, GLM-4.1V-9B-Thinking \citep{glmteam2025glm41v}, Grounding DINO-Tiny \citep{liu2023groundingdino}, InternVL3.5-14B \citep{wang2025internvl35}, MM-Grounding-DINO-Base \citep{zhao2024mmgroundingdino}, and five Qwen3-VL variants \citep{bai2025qwen3vl}. The proprietary model group contains Doubao-Seed-2.1-Pro \citep{bytedanceseed2026seed2} and GPT-5.6-sol \citep{openai2026gpt56}.

Qwen3-VL outputs normalized bounding-box coordinates in the range $[0,1000]$. Before evaluation, we rescale the predictions to the original image resolution and convert both predicted and ground-truth boxes to a unified $[x_1,y_1,w,h]$ format for IoU computation. The primary case-level metric is ACC (\%) at IoU@0.5. For case $i$, let $c_i$ denote the correctness indicator
defined in Section~\ref{sec:family_formulation}. Case-level
accuracy over a set of $N$ cases is
\begin{equation}
  \textstyle  \operatorname{ACC}
    =
    \frac{100}{N}
    \sum_{i=1}^{N} c_i.
\end{equation}
We report equal-weight five-task macro ACC and Family ACC. Overall ACC is the mean of macro Positive and Negative ACC:
\begin{equation}
  \operatorname{Overall}
  =
  \frac{\operatorname{Macro\,Pos.}
  + \operatorname{Macro\,Neg.}}{2}.
\end{equation}
For Quantity, we additionally report precision and recall at IoU@0.5 in the supplementary material.

\subsection{Benchmark Results}

Table~\ref{tab:main_results} reports case-level and strict family accuracy on the 1,024-case Test split. We first analyze the 13 baseline systems; the final row reports our Short-CoT-adapted model, discussed below.

\begin{table*}[t]
    
    \centering
    \setlength{\tabcolsep}{2.0pt}
    \small
    \resizebox{\textwidth}{!}{%
    \begin{tabular}{
        l
        rrr 
        rrr 
        rrr 
        rrr 
        rrr
    }
        \toprule
        & \multicolumn{3}{c}{\bfseries Attribute}
        & \multicolumn{3}{c}{\bfseries Quantity}
        & \multicolumn{3}{c}{\bfseries Disambiguation}
        & \multicolumn{3}{c}{\bfseries Spatial}
        & \multicolumn{3}{c}{\bfseries Language} \\

        \bfseries Model
        & \bfseries Pos.
        & \bfseries Neg.
        & \bfseries Fam.
        & \bfseries Pos.
        & \bfseries Neg.
        & \bfseries Fam.
        & \bfseries Pos.
        & \bfseries Neg.
        & \bfseries Fam.
        & \bfseries Pos.
        & \bfseries Neg.
        & \bfseries Fam.
        & \bfseries Pos.
        & \bfseries Neg.
        & \bfseries Fam. \\
        \midrule

        \multicolumn{16}{c}{\itshape Open-weight models} \\

        Grounding DINO-Tiny
        & 44.00 & 40.00 & 28.00
        & 16.44 & 8.22 & 0.00
        & 43.00 & 16.00 & 0.00
        & 40.00 & 40.00 & 20.00
        & 40.00 & 1.00 & 1.82 \\
        
        MM-Grounding-DINO-Base
        & 62.00 & 50.00 & 42.00
        & 20.55 & 2.74 & 2.74
        & 67.00 & 35.67 & 0.00
        & 60.00 & 53.33 & 34.67
        & 14.55 & 1.00 & 1.82 \\
        
        \midrule
        
        Kosmos-2
        & 0.00 & 0.00 & 0.00
        & 1.37 & 0.00 & 0.00
        & 15.00 & 6.33 & 0.00
        & 0.00 & 0.00 & 0.00
        & 1.82 & 0.00 & 0.00 \\

        Gemma-4-12B-IT
        & 56.00 & 54.00 & 44.00
        & 13.70 & 17.81 & 6.85
        & 51.00 & 26.67 & 0.00
        & 77.33 & 68.00 & 58.67
        & 32.73 & 18.00 & 16.36 \\

        GLM-4.1V-9B-Thinking
        & 68.00 & 66.00 & 58.00
        & 35.62 & 17.81 & 1.37
        & 76.00 & 47.33 & 4.00
        & 86.67 & 66.67 & 58.67
        & 47.27 & 22.00 & 21.82 \\

        InternVL3.5-14B
        & 80.00 & 66.00 & 60.00
        & 54.79 & 39.04 & 15.07
        & \textbf{79.00} & 44.00 & 0.00
        & 90.67 & 62.67 & 61.33
        & 50.91 & 37.00 & 38.18 \\

        Qwen3-VL-2B
        & 80.00 & 64.00 & 60.00
        & 63.01 & 21.23 & 1.37
        & 66.00 & 36.33 & 0.00
        & 88.00 & 62.67 & 57.33
        & 47.27 & 47.00 & 32.73 \\

        Qwen3-VL-4B
        & 82.00 & 72.00 & 70.00
        & 56.16 & 23.97 & 13.70
        & 74.00 & 41.67 & 0.00
        & \textbf{92.00} & 64.00 & 61.33
        & 67.27 & 40.00 & 27.27 \\

        Qwen3-VL-8B
        & 76.00 & 66.00 & 56.00
        & 64.38 & 26.03 & 6.85
        & 77.00 & 49.00 & 4.00
        & 88.00 & 77.33 & 72.00
        & 49.09 & 18.00 & 12.73 \\

        Qwen3-VL-32B
        & 76.00 & 72.00 & 60.00
        & 65.75 & 39.73 & 8.22
        & 78.00 & 50.67 & 2.00
        & \textbf{92.00} & 72.00 & 69.33
        & \textbf{70.91} & 49.00 & 45.45 \\

        Qwen3-VL-30B-A3B
        & 70.00 & 64.00 & 52.00
        & 67.12 & 30.82 & 4.11
        & 72.00 & 45.33 & 2.00
        & 86.67 & 77.33 & 68.00
        & 49.09 & 40.00 & 30.91 \\

        \midrule

        \multicolumn{16}{c}{\itshape Proprietary models} \\

        Doubao-Seed-2.1-Pro
        & 84.00 & 74.00 & 70.00
        & 64.38 & 55.48 & 26.03
        & 76.00 & 50.00 & 10.00
        & 88.00 & 73.33 & 68.00
        & 69.09 & \textbf{57.00} & \textbf{47.27} \\

        GPT-5.6-sol
        & 82.00 & \textbf{78.00} & 70.00
        & \textbf{73.97} & 49.32 & 27.40
        & 78.00 & 50.00 & 0.00
        & 90.67 & 58.67 & 58.67
        & \textbf{70.91} & 55.00 & 45.45 \\

        \midrule
        \rowcolor{blue!8}\textbf{Ours}
        & \textbf{88.00}
        & 74.00
        & \textbf{74.00}
        & \textbf{73.97}
        & \textbf{60.27}
        & \textbf{53.42}
        & 74.00
        & \textbf{58.67}
        & \textbf{16.00}
        & \textbf{92.00}
        & \textbf{81.33}
        & \textbf{77.33}
        & \textbf{70.91}
        & 56.00
        & 40.00 \\
        \bottomrule
    \end{tabular}%
    }
    \caption{Case-level and strict family accuracy (\%) on the 1,024-case CounterGround Test split. Pos., Neg., and Fam. denote accuracy on positive reference cases, counterfactual challenge cases, and complete families, respectively. Bold numbers are the best in each column; the final row reports our Short-CoT-adapted model.}
    \label{tab:main_results}
\end{table*}
Across the 13 baseline systems, macro Positive accuracy averages $60.00\%$, whereas macro Negative accuracy averages $42.43\%$, a 17.57-percentage-point decrease. The gap appears across open-weight MLLMs, grounding-specific models, and proprietary models, indicating that locating a plausible object does not ensure that the complete query condition is followed. Doubao-Seed-2.1-Pro reaches $76.29\%$ Positive and $61.96\%$ Negative accuracy, while GPT-5.6-sol reaches $79.11\%$ and $58.20\%$. Within the Qwen3-VL family, increasing scale improves several tasks but does not remove the inconsistency: Qwen3-VL-32B decreases from $76.53\%$ to $56.68\%$. For Qwen3-VL-8B, challenge ACC on Preserve and Rebind transitions with unchanged output cardinality is 52.38\% and 57.00\%, respectively.

Family ACC imposes a stricter criterion by requiring every member of a source family to be predicted correctly. For example, Qwen3-VL-8B reaches $64.38\%$ Positive and $26.03\%$ Negative accuracy on Quantity but only $6.85\%$ Family ACC. Disambiguation is even stricter: several baseline models exceed $75\%$ Positive accuracy, yet the best baseline Family ACC is $10.00\%$ because each family contains eight jointly evaluated cases. The divergence between case and family accuracy exposes unstable target-set updates that case-level averages conceal; cross-task Family ACC differences also reflect the number of required simultaneous successes.

\subsection{Reasoning Supervision as a Controlled Mitigation}

The benchmark failures suggest that a model can identify a semantically
  related candidate and emit coordinates before verifying every query
  condition. Chain-of-thought supervision makes intermediate reasoning
  explicit \citep{wei2022chain}. We use this established technique as a
  controlled mitigation.
  Specifically, existing task traces are deterministically compressed into
  concise, task-specific condition checks before answer generation. We refer
  to this instantiation as Short-CoT in the analysis, while the corresponding model is labeled Ours in the result
tables.

The model emits the condition check inside \texttt{\textless think\textgreater} and the final response inside \texttt{\textless answer\textgreater}. The answer contains only a normalized JSON array of $[x_1,y_1,x_2,y_2]$ boxes in the range 0--1000 and uses \texttt{[[]]} as the canonical empty representation. Evaluation is performed on the normalized target-box list defined in Section 3.1. Separating the two outputs prevents the intermediate supervision from directly copying the localization target.

We fine-tune Qwen3-VL-8B-Instruct with LoRA for three epochs and use the final checkpoint for evaluation. LoRA is applied to all target modules with rank~16, alpha~32, and dropout~0.05. The learning rate is $1\times10^{-4}$, the per-device batch size is 2, the gradient accumulation step is 4, and the warmup ratio is 0.03. Training uses bfloat16 precision and gradient checkpointing, and intermediate checkpoints are saved periodically for the training-dynamics analysis. Unless otherwise specified, all remaining model and training configurations follow the default settings of the official Qwen3-VL implementation. All fine-tuning experiments are conducted on NVIDIA A100 GPUs.

\begin{figure}[t]
    \centering
    \includegraphics[width=0.95\columnwidth]{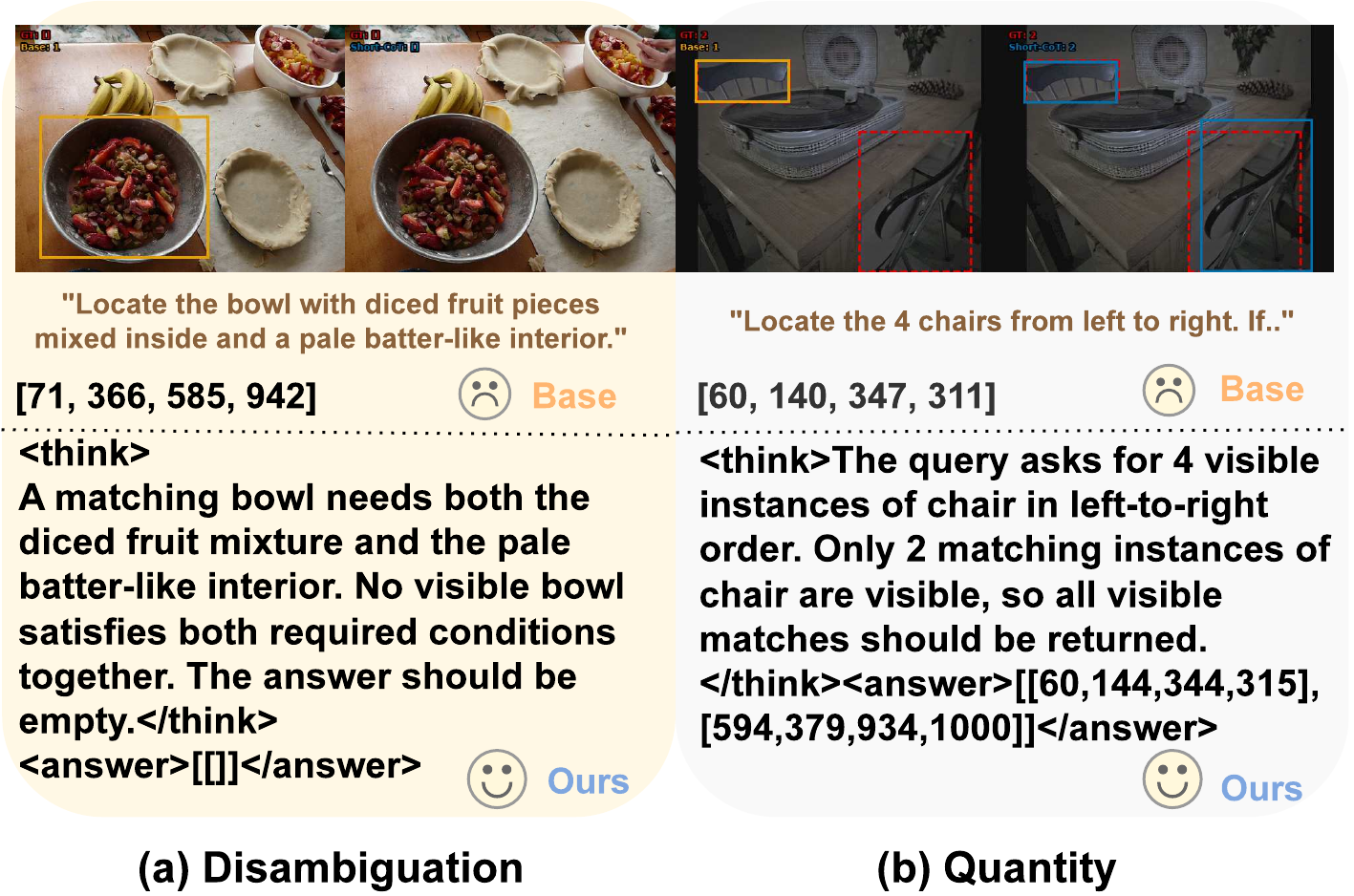}
    \caption{Qualitative comparison between the untuned Qwen3-VL-8B backbone
(Base) and our Short-CoT-fine-tuned model (Ours). Raw model outputs are
shown below each example. Orange and blue annotations denote the predictions
of Base and Ours, respectively, while red dashed boxes indicate the ground
truth. Ours rejects the invalid match in (a) and returns all valid instances
in (b).}
    \label{fig:thinking_visualization}
\end{figure}

Our adapted model obtains the highest case-level macro accuracy in Table~\ref{tab:main_results}.
Relative to the Qwen3-VL-8B backbone, these values improve Positive and Negative accuracy by 8.89 and 18.78 points. Figure~\ref{fig:thinking_visualization} provides two examples in which the adapted model corrects errors made by the backbone in relational and quantity reasoning.

The family-level results show that the gain extends beyond isolated cases. The five-task macro Family ACC increases from $30.32\%$ for Qwen3-VL-8B to $52.15\%$ for our adapted model, which achieves the highest Family ACC on all four visual tasks. Quantity provides the clearest example: Family ACC rises from $6.85\%$ to $53.42\%$, indicating that the intervention improves coordinated decisions across smaller, equal, and larger variants rather than only the easier positive cases. Disambiguation remains difficult because one error among eight members invalidates the entire family, but our adapted model still raises Family ACC from $4.00\%$ to $16.00\%$. Language remains a boundary case. Our adapted model reaches $40.00\%$ Family ACC, below Doubao-Seed-2.1-Pro at $47.27\%$ and the larger Qwen3-VL-32B at $45.45\%$, but above 8B--14B open-weight baselines listed in Table~\ref{tab:main_results}.

\subsection{Condition-Focused vs. Process-Focused Reasoning Supervision}
The preceding example shows that a concise condition check can correct an otherwise incorrect prediction. We next test whether more detailed reasoning supervision further improves grounding. Specifically, we examine how the organization of reasoning supervision affects grounding performance. Unlike Short-CoT, which deterministically compresses each trace into the decisive condition check, Long-CoT provides a detailed, structured reasoning trace that includes query interpretation, candidate inspection, condition-by-condition verification, and answer selection. Its intermediate steps may also refer to candidate coordinates.

Short-CoT exceeds Long-CoT by 12.47, 3.05, and 7.75 points on positive, negative, and overall accuracy. Qualitative inspection found intermediate candidate coordinates before some incorrect outputs and uncertainty statements before some false null decisions. Because these patterns were not counted exhaustively, they do not establish prevalence or causality; Long-CoT's smaller gap mainly reflects its lower positive accuracy.

\begin{table}[t]
    
    \centering
    \small
    \begin{tabular}{lrrrr}
        \toprule
        Supervision & Positive & Negative & Gap $\downarrow$ & Overall \\
        \midrule
        \textbf{Short-CoT} & \textbf{79.78} & \textbf{66.05} & 13.73 & \textbf{72.92} \\
        Long-CoT & 67.31 & 63.00 & \textbf{4.31} & 65.16 \\
        \bottomrule
    \end{tabular}
    \caption{Concise versus long reasoning supervision. Values are five-task macro ACC (\%).}
    \label{tab:rationale_length}
\end{table}

\subsection{Training Dynamics and Decoding Sensitivity}

\begin{figure}[t]
    \centering
    \includegraphics[width=\linewidth]{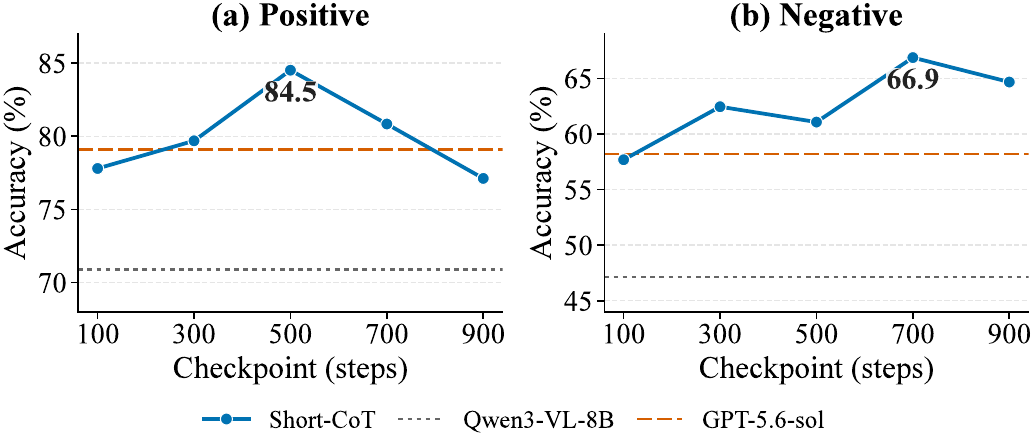}
    \caption{Checkpoint dynamics for positive and counterfactual five-task macro accuracy.}
    \label{fig:checkpoint}
\end{figure}

Figure~\ref{fig:checkpoint} presents the performance of several early checkpoints, illustrating that checkpoint performance is not monotonic. Positive accuracy peaks at step 500, whereas Negative and Overall accuracy peak at step 700. Step 900 yields the smallest Positive--Negative gap but lower absolute performance, indicating that positive-case accuracy alone is insufficient for checkpoint selection.

\begin{figure}[t]
    \centering
    \includegraphics[width=\linewidth]{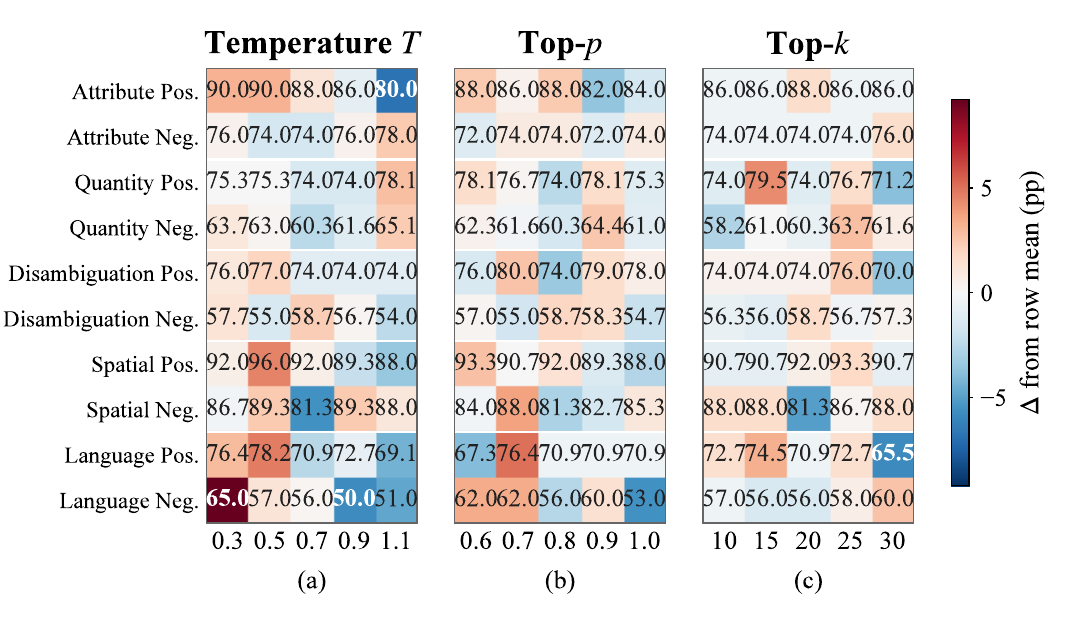}
    \caption{Decoding sensitivity across the five tasks. Panels (a)--(c) vary temperature, top-$p$, and top-$k$, respectively. Rows show Positive and Counterfactual accuracy across five tasks, and columns show the evaluated decoding settings. Cell text reports absolute ACC; red and blue indicate deviations above and below the corresponding row mean.}
    \label{fig:decoding_sensitivity}
\end{figure}

We further vary temperature, top-$p$, and top-$k$ while holding the remaining evaluation configuration fixed. Figure~\ref{fig:decoding_sensitivity} shows the resulting task-level variation, with colors centered within each task--condition row. 

Across all three sweeps, the observed changes are smaller than the 18.78-point Negative improvement over the Qwen3-VL-8B backbone. This difference suggests that the main gain is not attributable solely to any tested decoding setting, although Language remains comparatively sensitive to decoding settings.

Together, these analyses show that model selection should consider positive and counterfactual accuracy jointly across checkpoints and decoding settings, rather than relying on one condition alone.

\section{Conclusions}
\label{sec:conclusions}

Visual grounding robustness requires a model to update its complete target set when visual or linguistic conditions change. Evaluation across 13 baseline systems reveals a persistent Positive--Negative gap, while strict Family ACC shows that individually correct predictions can still be inconsistent across controlled variants of the same source. The controlled reasoning supervision experiment improves the Qwen3-VL-8B backbone, especially on counterfactual challenge cases, but the analysis also identifies limitations associated with task type, family size, training stage, and decoding settings.

\bibliographystyle{plainnat}
\bibliography{library}

% Editable supplementary appendix, retained in full after the references.
% Full editable appendix entry point. The appendix keeps the standalone ZIP
% layout while remaining part of the same compiled manuscript.
\clearpage
\onecolumn
\newgeometry{margin=0.75in}
\appendix
\thispagestyle{empty}
\markboth{}{}
\markright{}
\vfill
\noindent\makebox[\textwidth][c]{\LARGE\bfseries Appendix}\par
\vspace{1.5em}
\noindent\makebox[\textwidth][c]{%
    \begin{minipage}{0.82\textwidth}
        \noindent\textbf{A}\quad\parbox[t]{0.76\linewidth}{Training Dynamics, Decoding Sensitivity, and Quantity Analysis}
        \hfill\pageref{app:training_decoding_quantity}\par\vspace{0.4em}
        \noindent\textbf{B}\quad\parbox[t]{0.76\linewidth}{Benchmark Composition and Split-Wise Statistics}
        \hfill\pageref{app:splits}\par\vspace{0.4em}
        \noindent\textbf{C}\quad\parbox[t]{0.76\linewidth}{Benchmark Generation Prompts}
        \hfill\pageref{app:generation_prompts}\par\vspace{0.4em}
        \noindent\textbf{D}\quad\parbox[t]{0.76\linewidth}{Representative Dataset Examples}
        \hfill\pageref{app:dataset_examples}\par\vspace{0.4em}
        \noindent\textbf{E}\quad\parbox[t]{0.76\linewidth}{Long-CoT and Short-CoT Training Example}
        \hfill\pageref{app:cot_training_case}\par\vspace{0.4em}
        \noindent\textbf{F}\quad\parbox[t]{0.76\linewidth}{Long-CoT vs. Short-CoT: A Quantity-Smaller Example}
        \hfill\pageref{app:cot_case}\par
    \end{minipage}%
}
\vfill
\clearpage
% Force the appendix body to use the standalone ZIP's single-column layout.
\onecolumn
% Standalone title is defined in supplementary_main.tex.
% \section{Supplementary Material}
% \label{sec:supplementary}

All supplementary evaluation results use the current 1,024-case
CounterGround Test split.

\section{Training Dynamics, Decoding Sensitivity, and Quantity Analysis}
\label{app:training_decoding_quantity}
\label{app:quantity_metrics}

\paragraph{Training dynamics and decoding sensitivity.}
Table~\ref{tab:checkpoints} presents the task-level checkpoint results.
Step 500 gives the strongest positive results for Attribute, Quantity,
and Language, while tying step 100 on Spatial. The strongest negative
results are distributed across later checkpoints: step 700 performs best
on Quantity, Spatial, and Language, whereas Disambiguation continues to
improve through step 900. This task-level variation explains why the
macro checkpoint trend reported in the main paper is non-monotonic.

\begin{table*}[!t]
    \centering
    \caption{Task-level checkpoint dynamics of Ours.
    Values are ACC (\%) on positive reference and negative challenge cases.
    Bold indicates the best result in each task--role column.}
    \label{tab:checkpoints}

    \small
    \setlength{\tabcolsep}{3pt}

    \begin{tabular*}{\textwidth}{
        @{\extracolsep{\fill}}
        r*{10}{r}
        @{}
    }
        \toprule
        & \multicolumn{2}{c}{Attribute}
        & \multicolumn{2}{c}{Quantity}
        & \multicolumn{2}{c}{Disambiguation}
        & \multicolumn{2}{c}{Spatial}
        & \multicolumn{2}{c}{Language} \\

        \cmidrule(lr){2-3}
        \cmidrule(lr){4-5}
        \cmidrule(lr){6-7}
        \cmidrule(lr){8-9}
        \cmidrule(lr){10-11}

        Step
        & Pos. & Neg.
        & Pos. & Neg.
        & Pos. & Neg.
        & Pos. & Neg.
        & Pos. & Neg. \\

        \midrule
        100
        & 76.00 & 68.00
        & 65.75 & 53.42
        & \textbf{79.00} & 42.67
        & \textbf{97.33} & 69.33
        & 70.91 & 55.00 \\

        300
        & 84.00 & 68.00
        & 76.71 & 58.90
        & 74.00 & 46.33
        & 94.67 & 80.00
        & 69.09 & 59.00 \\

        500
        & \textbf{86.00} & \textbf{74.00}
        & \textbf{79.45} & 62.33
        & 78.00 & 47.33
        & \textbf{97.33} & 70.67
        & \textbf{81.82} & 51.00 \\

        700
        & 84.00 & \textbf{74.00}
        & 75.34 & \textbf{63.01}
        & 72.00 & 47.67
        & 94.67 & \textbf{82.67}
        & 78.18 & \textbf{67.00} \\

        900
        & 76.00 & 72.00
        & 75.34 & 62.33
        & 75.00 & \textbf{54.00}
        & 92.00 & 80.00
        & 67.27 & 55.00 \\

        \bottomrule
    \end{tabular*}
\end{table*}

Table~\ref{tab:decoding_sensitivity} summarizes the sensitivity of the
fixed Short-CoT model to different decoding settings. Negative macro ACC
spans 3.76 points across the tested temperatures and 2.54 points in each
top-$p$ and top-$k$ sweep. Because each sweep varies only one parameter
over a limited range, these results do not characterize interactions
among decoding parameters.

\begin{table*}[!t]
    \centering
    \caption{Five-task macro ACC (\%) under different decoding settings.
    Bold indicates the best Overall result within each sweep.}
    \label{tab:decoding_sensitivity}

    \footnotesize
    \setlength{\tabcolsep}{3pt}

    \begin{tabular}{@{}llrrr@{}}
        \toprule
        Sweep & Setting & Positive & Negative & Overall \\
        \midrule

        Temperature
        & 0.3 & 81.94 & 69.81 & \textbf{75.87} \\
        & 0.5 & 83.30 & 67.67 & 75.49 \\
        & 0.7 & 79.78 & 66.05 & 72.92 \\
        & 0.9 & 79.21 & 66.73 & 72.97 \\
        & 1.1 & 77.83 & 67.21 & 72.52 \\

        \addlinespace
        top-$p$
        & 0.6 & 80.54 & 67.47 & 74.00 \\
        & 0.7 & 81.95 & 68.13 & \textbf{75.04} \\
        & 0.8 & 79.78 & 66.05 & 72.92 \\
        & 0.9 & 79.86 & 67.48 & 73.67 \\
        & 1.0 & 79.25 & 65.59 & 72.42 \\

        \addlinespace
        top-$k$
        & 10 & 79.47 & 66.71 & 73.09 \\
        & 15 & 80.93 & 66.99 & 73.96 \\
        & 20 & 79.78 & 66.05 & 72.92 \\
        & 25 & 80.95 & 67.81 & \textbf{74.38} \\
        & 30 & 76.67 & 68.59 & 72.63 \\

        \bottomrule
    \end{tabular}
\end{table*}

\paragraph{Quantity precision, recall, and family accuracy.}
Table~\ref{tab:quantity_metrics} reports the detailed Quantity results,
including exact-set accuracy, pooled one-to-one box precision and recall
at IoU@0.5, and family-level accuracy.

\begin{table*}[!t]
    \centering
    \caption{Quantity results (\%) at IoU@0.5. Positive and Negative
    report exact-set ACC together with pooled one-to-one box precision
    (P) and recall (R); Family ACC requires all three Quantity variants
    to be correct. Bold indicates the best result in each column.}
    \label{tab:quantity_metrics}

    \small
    \setlength{\tabcolsep}{3.8pt}

    \begin{tabular*}{\textwidth}{
        @{\extracolsep{\fill}}
        lrrrrrrr
        @{}
    }
        \toprule
        & \multicolumn{3}{c}{Positive}
        & \multicolumn{3}{c}{Negative}
        & \multicolumn{1}{c}{Family} \\

        \cmidrule(lr){2-4}
        \cmidrule(lr){5-7}
        \cmidrule(lr){8-8}

        Model & ACC & P & R & ACC & P & R & ACC \\
        \midrule

        Grounding DINO-Tiny
        & 16.44 & 55.88 & 16.10
        & 8.22 & \textbf{96.20} & 17.67
        & 0.00 \\

        MM-Grounding-DINO-Base
        & 20.55 & 36.21 & 17.80
        & 2.74 & 47.31 & 10.23
        & 2.74 \\

        \midrule

        Kosmos-2
        & 1.37 & 4.11 & 2.54
        & 0.00 & 6.16 & 2.09
        & 0.00 \\

        Gemma-4-12B-IT
        & 13.70 & 29.08 & 34.75
        & 17.81 & 33.33 & 37.44
        & 6.85 \\

        GLM-4.1V-9B-Thinking
        & 35.62 & 54.72 & 49.15
        & 17.81 & 71.97 & 40.00
        & 1.37 \\

        InternVL3.5-14B
        & 54.79 & 58.54 & 61.02
        & 39.04 & 72.97 & 69.07
        & 15.07 \\

        Qwen3-VL-2B
        & 63.01 & 70.97 & 55.93
        & 21.23 & 73.33 & 40.93
        & 1.37 \\

        Qwen3-VL-4B
        & 56.16 & 67.78 & 51.69
        & 23.97 & 68.40 & 36.74
        & 13.70 \\

        Qwen3-VL-8B
        & 64.38 & 77.17 & 60.17
        & 26.03 & 76.73 & 36.05
        & 6.85 \\

        Qwen3-VL-32B
        & 65.75 & 71.29 & 61.02
        & 39.73 & 84.68 & 43.72
        & 8.22 \\

        Qwen3-VL-30B-A3B
        & 67.12 & \textbf{77.17} & 60.17
        & 30.82 & 77.74 & 47.91
        & 4.11 \\

        \midrule

        Doubao-Seed-2.1-Pro
        & 64.38 & 76.11 & 72.88
        & 55.48 & 81.49 & 73.72
        & 26.03 \\

        GPT-5.6-sol
        & \textbf{73.97} & 73.73 & \textbf{73.73}
        & 49.32 & 74.77 & \textbf{74.42}
        & 27.40 \\

        \midrule

        \rowcolor{blue!8}\textbf{Ours}
        & \textbf{73.97} & 72.23 & 67.80
        & \textbf{60.27} & 75.24 & 72.09
        & \textbf{53.42} \\

        \bottomrule
    \end{tabular*}
\end{table*}

\paragraph{Answer-only adaptation and out-of-distribution validation.}
To separate the effect of condition-focused rationale supervision from
ordinary supervised adaptation, we evaluate no-rationale LoRA (w/o CoT) on
a validation subset using the same answer format as Short-CoT. Here,
Ref-Cond. denotes challenge ACC conditioned on a correct reference case.
The validation results are reported in Table~\ref{tab:no_rationale_validation}.

\begin{table}[!t]
    \centering
    \caption{Validation comparison of no-rationale LoRA and Short-CoT LoRA
    (ACC, \%). Ref-Cond. denotes challenge accuracy given a correct reference.}
    \label{tab:no_rationale_validation}
    \small
    \setlength{\tabcolsep}{6pt}
    \begin{tabular}{@{}lrr@{}}
        \toprule
        Metric & w/o CoT & Short-CoT \\
        \midrule
        Attribute & 77.00 & 81.00 \\
        Disamb. Ref-Cond. & 66.67 & 68.02 \\
        Disamb. Rebind & 68.00 & 70.00 \\
        Language Ref-Cond. & 73.61 & 66.15 \\
        \bottomrule
    \end{tabular}
\end{table}

Short-CoT benefits joint-condition verification through stronger
condition--target binding, whereas no-rationale LoRA favors target-preserving
localization. We also collect GroundingME-A, an out-of-distribution subset
with different image sources and scenes, more crowded high-resolution images,
and smaller or occluded targets. Table~\ref{tab:groundingme_ood} reports the
improvement of Ours over Qwen3-VL-8B on the four GroundingME-A categories.

\begin{table}[!t]
    \centering
    \caption{GroundingME-A out-of-distribution gains of Ours over
    Qwen3-VL-8B, reported in percentage points.}
    \label{tab:groundingme_ood}
    \small
    \begin{tabular}{@{}lr@{}}
        \toprule
        Category & Gain (pp) \\
        \midrule
        Rejection & +2.49 \\
        Appearance & +3.85 \\
        State & +9.62 \\
        Component & +3.92 \\
        \bottomrule
    \end{tabular}
\end{table}

The training target is condition following rather than multilingual
representation learning. Therefore, Language performance remains dependent
on the multilingual capacity of the underlying backbone.

\section{Benchmark Composition and Split-Wise Statistics}
\label{app:splits}

\begin{figure}[t]
    \centering
    \includegraphics[width=\columnwidth]{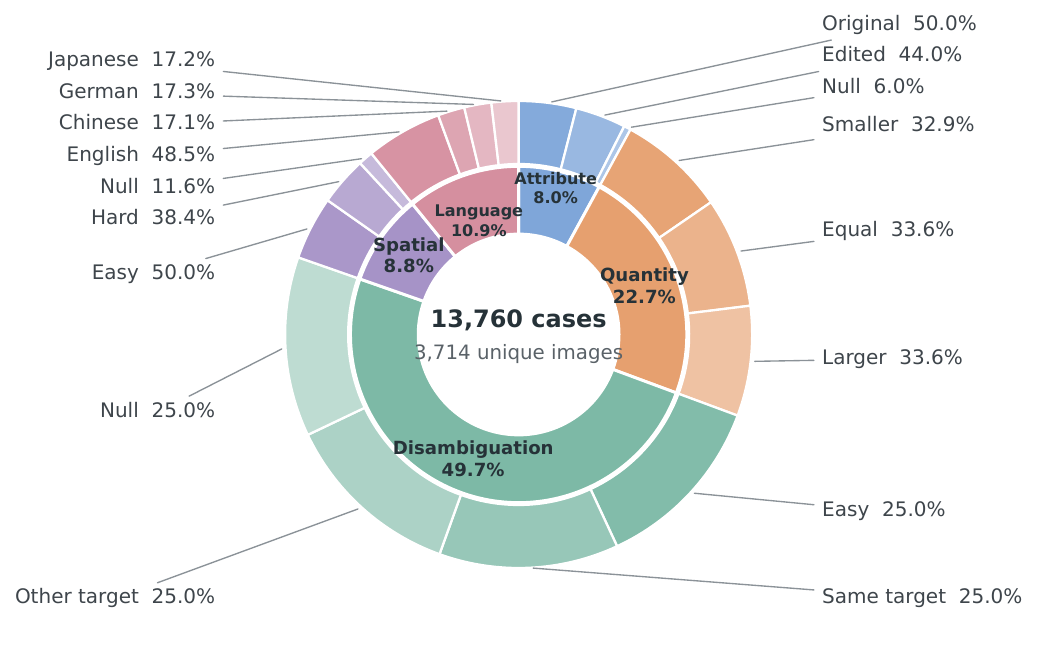}
    \caption{Hierarchical composition of the complete CounterGround benchmark. The center reports 13,760 cases and 3,714 unique images. The inner ring shows each benchmark task's share of all cases, while the outer ring partitions each task into its case variants and reports their percentages within the corresponding task.}
    \label{fig:dataset_composition}
\end{figure}

\begin{figure}[t]
    \centering
    \includegraphics[width=\columnwidth]{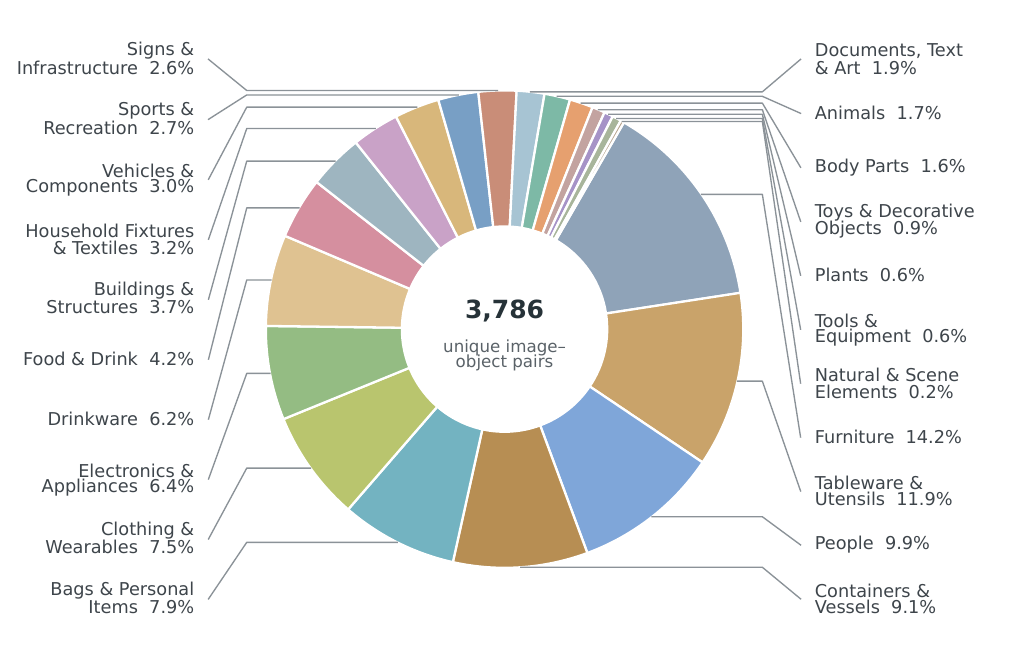}
    \caption{Object-category distribution after counting each target label once per image, regardless of how many cases use it. The 3,786 resulting targets come from 3,714 images; 72 images contain two target labels. For a more informative category-level view, the broad Tableware \& Containers group is divided into Tableware \& Utensils, Containers \& Vessels, and Drinkware; Furniture is the largest displayed category at 14.2\%.}
    \label{fig:object_category_distribution}
\end{figure}

Figures~\ref{fig:dataset_composition} and
\ref{fig:object_category_distribution} summarize the complete benchmark.
Table~\ref{tab:split_variant_statistics} resolves the case composition by
split, reporting the role and number of cases for every task variant.

\begin{table*}[!t]
    \centering
    \caption{Split-wise case counts for all CounterGround variants.
    Positive variants are reference conditions, while negative variants
    are challenge conditions.}
    \label{tab:split_variant_statistics}

    \small
    \renewcommand{\arraystretch}{1.05}

    \begin{tabular*}{\textwidth}{
        @{\extracolsep{\fill}}
        lllrrr
        @{}
    }
        \toprule
        Task & Variant & Role & Train & Extra & Test \\
        \midrule

        Attribute
        & Original image & Positive
        & 486 & 11 & 50 \\

        Attribute
        & Edited image & Negative
        & 400 & 37 & 44 \\

        Attribute
        & Null & Negative
        & 59 & 1 & 6 \\

        \midrule

        Quantity
        & Smaller & Positive
        & 911 & 43 & 73 \\

        Quantity
        & Equal & Negative
        & 331 & 644 & 73 \\

        Quantity
        & Larger & Negative
        & 911 & 64 & 73 \\

        \midrule

        Spatial
        & Easy & Positive
        & 524 & 5 & 75 \\

        Spatial
        & Hard & Negative
        & 278 & 136 & 50 \\

        Spatial
        & Null & Negative
        & 82 & 33 & 25 \\

        \midrule

        Disambiguation
        & Easy & Positive
        & 1,194 & 416 & 100 \\

        Disambiguation
        & Complex, different target & Negative
        & 346 & 1,264 & 100 \\

        Disambiguation
        & Complex, same target & Negative
        & 220 & 1,390 & 100 \\

        Disambiguation
        & Null & Negative
        & 397 & 1,213 & 100 \\

        \midrule

        Language
        & English & Positive
        & 667 & 3 & 55 \\

        Language
        & Chinese & Negative
        & 132 & 91 & 32 \\

        Language
        & German & Negative
        & 135 & 90 & 33 \\

        Language
        & Japanese & Negative
        & 134 & 88 & 35 \\

        \bottomrule
    \end{tabular*}
\end{table*}

The retained Extra split is challenge-heavy in every task.
Disambiguation is concentrated in its three challenge variants, while
the Language portion is almost entirely non-English. In Test,
Attribute and Spatial contain equal numbers of positive and negative
cases. Quantity contains two negative cases per positive case, and
Disambiguation contains three, reflecting their respective variant
structures.

An abridged normalized GQA source record is shown below. It illustrates
the image dimensions and the object categories, attributes,
$[x,y,w,h]$ boxes, and object-ID relations stored for candidate-pool
construction; unrelated objects and relations are omitted.

\clearpage
\vspace{1mm}
\begingroup
\setlength{\fboxsep}{0pt}
\setlength{\fboxrule}{0.5pt}
\noindent\fcolorbox{CGBlue!55}{CGBlue!8}{%
    \begin{minipage}{0.965\columnwidth}
        \colorbox{CGBlue}{%
            \makebox[\linewidth][l]{%
                \hspace{5pt}\color{white}\bfseries
                Abridged GQA Scene-Graph Record}}
        \vspace{4pt}

        \hspace*{0.03\linewidth}%
        \begin{minipage}{0.92\linewidth}
            \ttfamily\scriptsize\raggedright
            \{\par
            \hspace*{1em}"image\_id": "2386621",\par
            \hspace*{1em}"width": 500, "height": 375,\par
            \hspace*{1em}"objects": [\par
            \hspace*{2em}\{"object\_id": "681267", "name": "banana",\par
            \hspace*{3em}"attributes": ["small", "yellow"],\par
            \hspace*{3em}"bbox\_xywh": [248, 55, 64, 34],\par
            \hspace*{3em}"relations": [\{"name": "to the left of",\par
            \hspace*{4em}"object\_id": "681262"\}]\par
            \hspace*{2em}\},\par
            \hspace*{2em}\{"object\_id": "681262", "name": "straw",\par
            \hspace*{3em}"attributes": ["white", "plastic"],\par
            \hspace*{3em}"bbox\_xywh": [402, 55, 15, 95]\}\par
            \hspace*{1em}]\par
            \}
        \end{minipage}%
        \hspace*{0.03\linewidth}
        \vspace{5pt}
    \end{minipage}}
\endgroup

\FloatBarrier

\makeatletter
\setlength{\@dblfptop}{0pt}
\makeatother

\begin{figure*}[p]
    \section{Benchmark Generation Prompts}
    \label{app:generation_prompts}

    The following task-specific prompts preserve the generation constraints used
    for Disambiguation, Spatial, and Language. They govern candidate generation;
    retained cases are determined by the same validation pipeline. Each valid Disambiguation generation
    contains two easy, two complex-same-target, two complex-different-target,
    and two null cases.

    \vspace{2mm}
    \centering
    \begingroup
    \setlength{\fboxsep}{0pt}
    \setlength{\fboxrule}{0.5pt}
    \fcolorbox{CGBlue!55}{CGBlue!8}{%
        \begin{minipage}{0.98\textwidth}
            \colorbox{CGBlue}{%
                \makebox[\linewidth][l]{%
                    \hspace{5pt}\color{white}\bfseries
                    Disambiguation Generation Prompt}}
            \vspace{5pt}

            \hspace*{0.02\linewidth}%
            \begin{minipage}{0.95\linewidth}
                \setlength{\parindent}{0pt}
                \setlength{\parskip}{0pt}
                \ttfamily\small\raggedright
                \textbf{SYSTEM PROMPT}\par
                \vspace{2pt}\par
                You generate controlled visual-grounding queries from two images:\par
                \vspace{2pt}\par
                1. the original image;\par
                2. the same image with multiple red boxes marking candidate objects of one stated category.\par
                \vspace{2pt}\par
                Each candidate has a box\_index, object\_id, and bbox in [x, y, w, h] format. Always copy these values exactly. Never estimate, modify, reorder, or convert a bbox.\par
                \vspace{2pt}\par
                First verify the annotations:\par
                \vspace{2pt}\par
                * If any candidate box marks an object of the wrong category, return flagged=true with flag\_reason="wrong\_category".\par
                * If two or more candidate boxes mark the same physical object, return flagged=true with flag\_reason="duplicate\_boxes".\par
                * For flagged samples, generate no queries.\par
                \vspace{2pt}\par
                For a valid sample, select the most visually salient candidate as target A.\par
                \vspace{2pt}\par
                Prefer a target that is:\par
                \vspace{2pt}\par
                * large and clearly visible;\par
                * not heavily occluded;\par
                * visually distinctive;\par
                * easy to notice at a glance;\par
                * easy to describe using prominent visual features.\par
                \vspace{2pt}\par
                Avoid selecting a target that is:\par
                \vspace{2pt}\par
                * very small;\par
                * blurry;\par
                * heavily occluded;\par
                * difficult to distinguish from the other candidates.\par
                \vspace{2pt}\par
                Generate:\par
                \vspace{2pt}\par
                * exactly 2 easy positive queries for target A;\par
                * exactly 2 complex positive queries for target A;\par
                * exactly 2 complex answerable queries for other candidate objects;\par
                * exactly 2 compositional null queries.\par
                \textbf{QUERY STYLE CONTROL}\par
                \vspace{2pt}\par
                All generated queries must follow a controlled and visually consistent\par
                description style.\par
                \vspace{2pt}\par
                Use the following general form whenever possible:\par
                \vspace{2pt}\par
                "the \{object\_category\} with \{attribute phrase\}"\par
                \vspace{2pt}\par
                The natural-language queries must:\par
                \vspace{2pt}\par
                - begin with "locate the \{object\_category\}";\par
                - use lowercase unless capitalization is required by a proper noun;\par
                - avoid conversational wording;\par
                - avoid unnecessary determiners, explanations, and filler words;\par
                - avoid mentioning boxes, IDs, coordinates, annotations, or candidate numbers;\par
                - describe visible properties only;\par
                - use concise noun phrases rather than full explanatory sentences;\par
                - avoid switching between very different constructions such as\par
                \hspace*{0.70em}"the object that...", "look for...", "which one...", or "the one...".\par
                \vspace{2pt}\par
                Maintain similar linguistic style across easy, complex, and null queries.\par
                \vspace{2pt}\par
                The query type must not be obvious from surface form alone.\par
                \vspace{2pt}\par
                In particular:\par
                \vspace{2pt}\par
                - Do not make easy queries extremely short while making complex and null\par
                \hspace*{0.70em}queries excessively long.\par
                - Do not add unnecessary details merely to make a query look complex.\par
            \end{minipage}%
            \hspace*{0.02\linewidth}
            \vspace{6pt}
        \end{minipage}}
    \endgroup
\end{figure*}

\begin{figure*}[p]
    \centering
    \begingroup
    \setlength{\fboxsep}{0pt}
    \setlength{\fboxrule}{0.5pt}
    \fcolorbox{CGBlue!55}{CGBlue!8}{%
        \begin{minipage}{0.98\textwidth}
            \colorbox{CGBlue}{%
                \makebox[\linewidth][l]{%
                    \hspace{5pt}\color{white}\bfseries
                    Disambiguation Generation Prompt (continued)}}
            \vspace{5pt}

            \hspace*{0.02\linewidth}%
            \begin{minipage}{0.95\linewidth}
                \setlength{\parindent}{0pt}
                \setlength{\parskip}{0pt}
                \ttfamily\small\raggedright
                - Keep positive complex queries and null queries as similar as possible in\par
                \hspace*{0.70em}syntax, length, and attribute count.\par
                - When possible, express both positive complex and null queries using:\par
                \vspace{2pt}\par
                \hspace*{0.70em}"the \{object\_category\} with \{attribute 1\} and \{attribute 2\}"\par
                \vspace{2pt}\par
                - The distinction between a positive complex query and a null query should\par
                \hspace*{0.70em}come from attribute binding:\par
                \hspace*{0.70em}- in a positive complex query, all attributes belong to the same candidate;\par
                \hspace*{0.70em}- in a null query, the attributes belong to different candidates and no\par
                \hspace*{1.40em}single candidate satisfies the complete description.\par
                \vspace{2pt}\par
                Do not make null queries sound unnatural, contradictory, or obviously\par
                impossible.\par
                \vspace{2pt}\par
                These are soft limits. Do not sacrifice visual correctness or uniqueness\par
                only to satisfy the length range.\par
                \vspace{2pt}\par
                \textbf{EASY QUERY RULES}\par
                \vspace{2pt}\par
                * Both easy queries must uniquely identify target A.\par
                * Easy 1 must use target A's immediately noticeable feature.\par
                * Easy 2 must use a different simple and salient visual cue.\par
                * Easy 2 must not be a paraphrase of Easy 1.\par
                * Keep both easy queries direct and easy for user to locate.\par
                * Do not use negation, exclusion, nested references.\par
                * Prefer an immediately visible and salient cue.\par
                \vspace{2pt}\par
                \textbf{COMPLEX QUERY 1: FINE-GRAINED TARGET-A QUERY}\par
                \vspace{2pt}\par
                * Complex 1 must uniquely identify target A.\par
                * Do not reuse the most salient feature used in the easy queries.\par
                * Do not merely make an easy query longer.\par
                * Use subtle, local, fine-grained, and visually verifiable details.\par
                * Prefer components, texture, surface finish, local shape, small color patterns, pose details, hand position, object contact, state, orientation, or minor visual differences.\par
                \vspace{2pt}\par
                \textbf{COMPLEX QUERY 2: NEGATION-BASED TARGET-A QUERY}\par
                \vspace{2pt}\par
                * Complex 2 must also uniquely identify target A.\par
                * Begin with a broad description that could plausibly match target A and at least one competing candidate.\par
                * Add one negative clause that negates a fine-grained attribute uniquely present on a competing candidate.\par
                * The competing candidate must visibly have the negated attribute.\par
                * Target A must visibly lack that attribute.\par
                * Removing the negative clause should make the query ambiguous or substantially less discriminative.\par
                * Do not directly negate or exclude another candidate object.\par
                * Do not use wording such as:\par
                \vspace{2pt}\par
                \hspace*{0.70em}* "not the other object"\par
                \hspace*{0.70em}* "not the left object"\par
                \hspace*{0.70em}* "not the larger object"\par
                \hspace*{0.70em}* "not box O2"\par
                \hspace*{0.70em}* "excluding the rightmost object"\par
                * Negate only a subtle intrinsic property, component, state, texture, local appearance, pose detail, contact relation, or minor visual feature.\par
                * Do not negate category, obvious position, or the salient feature already used in the easy queries.\par
                \vspace{2pt}\par
                \textbf{COMPLEX QUERY 3: FINE-GRAINED OTHER-TARGET QUERY}\par
                \vspace{2pt}\par
                * Complex 3 must uniquely identify one candidate object different from target A.\par
                * Select whichever other candidate supports the clearest valid fine-grained description.\par
                * Use subtle positive details rather than obvious position.\par
                * Do not reuse a simple category-only description.\par
                * Include the exact box\_index, object\_id, and bbox of the described object.\par
            \end{minipage}%
            \hspace*{0.02\linewidth}
            \vspace{6pt}
        \end{minipage}}
    \endgroup
\end{figure*}

\begin{figure*}[p]
    \centering
    \begingroup
    \setlength{\fboxsep}{0pt}
    \setlength{\fboxrule}{0.5pt}
    \fcolorbox{CGBlue!55}{CGBlue!8}{%
        \begin{minipage}{0.98\textwidth}
            \colorbox{CGBlue}{%
                \makebox[\linewidth][l]{%
                    \hspace{5pt}\color{white}\bfseries
                    Disambiguation Generation Prompt (continued)}}
            \vspace{5pt}

            \hspace*{0.02\linewidth}%
            \begin{minipage}{0.95\linewidth}
                \setlength{\parindent}{0pt}
                \setlength{\parskip}{0pt}
                \ttfamily\small\raggedright
                \textbf{COMPLEX QUERY 4: NEGATION-BASED OTHER-TARGET QUERY}\par
                \vspace{2pt}\par
                * Complex 4 must identify a candidate object different from target A.\par
                * It may identify the same object as Complex 3 or a different non-A candidate.\par
                * Select whichever candidate supports the clearest and most meaningful negation-based distinction.\par
                * Begin with a broad description that plausibly matches at least two candidates.\par
                * Add one negative clause that negates a fine-grained attribute uniquely present on a competing candidate.\par
                * The target of Complex 4 must visibly lack the negated attribute.\par
                * Removing the negative clause should make the query ambiguous or substantially less discriminative.\par
                * Do not directly negate or exclude another boxed object.\par
                * Prefer query validity and uniqueness over forcing Complex 3 and Complex 4 to use the same target.\par
                \vspace{2pt}\par
                \textbf{GENERAL COMPLEX-QUERY RULES}\par
                \vspace{2pt}\par
                * Complex queries must be difficult because they depend on subtle visual discrimination, attribute binding, or negation understanding.\par
                * Complex queries must not be difficult merely because they are longer.\par
                * Do not invent attributes, objects, components, states, or relations.\par
                * Do not use box labels, object IDs, or coordinates inside the natural-language queries.\par
                * Every positive query must uniquely identify exactly one candidate object.\par
                \vspace{2pt}\par
                \textbf{NULL QUERY RULES}\par
                \vspace{2pt}\par
                * Construct two natural and plausible null queries by combining subtle attributes from at least two different candidate objects.\par
                * Every attribute in each null query must be visibly present on one candidate object.\par
                * No single candidate object may satisfy the full combination.\par
                * Each null query must fail because of cross-object attribute binding.\par
                * Do not invent any attribute.\par
                * Do not use self-contradictory wording.\par
                * Do not create the null query by simply changing the object category, an obvious color, or a directional word.\par
                * Do not create an impossible or nonsensical description.\par
                * Record the source candidate for each attribute used in the null query.\par
                * Reject the null construction if all attributes come from the same candidate.\par
                * Reject the null construction if any candidate actually satisfies the entire description.\par
                \vspace{2pt}\par
                Return only compact JSON matching the requested structure.\par
                \vspace{2pt}\par
                \textbf{USER PROMPT}\par
                \vspace{2pt}\par
                Object category: \{object\_category\}\par
                \vspace{2pt}\par
                Candidate boxes:\par
                \{candidate\_boxes\}\par
                \vspace{2pt}\par
                Use both the original image and the red-box image.\par
                \vspace{2pt}\par
                Select the most visually salient candidate as target A.\par
                \vspace{2pt}\par
                Generate:\par
                \vspace{2pt}\par
                * 2 easy queries for target A;\par
                * 1 fine-grained complex query for target A;\par
                * 1 negation-based complex query for target A;\par
                * 1 fine-grained complex query for another candidate;\par
                * 1 negation-based complex query for any candidate different from target A;\par
                * 2 compositional null queries.\par
            \end{minipage}%
            \hspace*{0.02\linewidth}
            \vspace{6pt}
        \end{minipage}}
    \endgroup
\end{figure*}

\begin{figure*}[p]
    \centering
    \begingroup
    \setlength{\fboxsep}{0pt}
    \setlength{\fboxrule}{0.5pt}
    \fcolorbox{CGBlue!55}{CGBlue!8}{%
        \begin{minipage}{0.98\textwidth}
            \colorbox{CGBlue}{%
                \makebox[\linewidth][l]{%
                    \hspace{5pt}\color{white}\bfseries
                    Disambiguation Generation Prompt (continued)}}
            \vspace{5pt}

            \hspace*{0.02\linewidth}%
            \begin{minipage}{0.95\linewidth}
                \setlength{\parindent}{0pt}
                \setlength{\parskip}{0pt}
                \ttfamily\small\raggedright
                \textbf{Important:}\par
                \vspace{2pt}\par
                * The two easy queries must use different salient cues.\par
                * Complex queries must not merely extend the easy queries.\par
                * Complex queries should avoid the salient features used by the easy queries.\par
                * A negation-based query must use a broad description that matches at least two candidates before the negative clause is added.\par
                * The negative clause must negate a subtle feature uniquely present on a competing candidate.\par
                * Never directly say that the target is not another boxed object.\par
                * Each null query must combine real subtle attributes from at least two different candidates, while matching no single candidate.\par
                * Copy every box\_index, object\_id, and bbox exactly from the candidate list.\par
                * The red boxes in IMAGE 2 are annotation aids for identifying candidate objects; they are not part of the scene.\par
                * Bboxes use [x, y, w, h].\par
                \vspace{2pt}\par
                \textbf{Return only:}\par
                \vspace{2pt}\par
                \{\par
                "flagged": false,\par
                "flag\_reason": "",\par
                "easy": [\par
                \{\par
                "query": "...",\par
                "box\_index": 1,\par
                "object\_id": "...",\par
                "bbox": [x, y, w, h]\par
                \},\par
                \{\par
                "query": "...",\par
                "box\_index": 1,\par
                "object\_id": "...",\par
                "bbox": [x, y, w, h]\par
                \}\par
                ],\par
                "complex\_same\_target": [\par
                \{\par
                "query": "...",\par
                "construction": "fine\_grained\_positive",\par
                "box\_index": 1,\par
                "object\_id": "...",\par
                "bbox": [x, y, w, h]\par
                \},\par
                \{\par
                "query": "...",\par
                "construction": "negate\_competitor\_unique\_attribute",\par
                "negated\_attribute": "...",\par
                "negated\_attribute\_source\_box\_index": 2,\par
                "box\_index": 1,\par
                "object\_id": "...",\par
                "bbox": [x, y, w, h]\par
                \}\par
                ],\par
            \end{minipage}%
            \hspace*{0.02\linewidth}
            \vspace{6pt}
        \end{minipage}}
    \endgroup
\end{figure*}

\begin{figure*}[p]
    \centering
    \begingroup
    \setlength{\fboxsep}{0pt}
    \setlength{\fboxrule}{0.5pt}
    \fcolorbox{CGBlue!55}{CGBlue!8}{%
        \begin{minipage}{0.98\textwidth}
            \colorbox{CGBlue}{%
                \makebox[\linewidth][l]{%
                    \hspace{5pt}\color{white}\bfseries
                    Disambiguation Generation Prompt (continued)}}
            \vspace{5pt}

            \hspace*{0.02\linewidth}%
            \begin{minipage}{0.95\linewidth}
                \setlength{\parindent}{0pt}
                \setlength{\parskip}{0pt}
                \ttfamily\small\raggedright
                "complex\_other\_targets": [\par
                \{\par
                "query": "...",\par
                "construction": "fine\_grained\_positive",\par
                "box\_index": 2,\par
                "object\_id": "...",\par
                "bbox": [x, y, w, h]\par
                \},\par
                \{\par
                "query": "...",\par
                "construction": "negate\_competitor\_unique\_attribute",\par
                "negated\_attribute": "...",\par
                "negated\_attribute\_source\_box\_index": 1,\par
                "box\_index": 3,\par
                "object\_id": "...",\par
                "bbox": [x, y, w, h]\par
                \}\par
                ],\par
                "null": [\par
                \{\par
                "query": "...",\par
                "attribute\_sources": [\par
                \{\par
                "attribute": "...",\par
                "source\_box\_index": 1,\par
                "source\_object\_id": "..."\par
                \},\par
                \{\par
                "attribute": "...",\par
                "source\_box\_index": 2,\par
                "source\_object\_id": "..."\par
                \}\par
                ]\par
                \},\par
                \{\par
                "query": "...",\par
                "attribute\_sources": [\par
                \{\par
                "attribute": "...",\par
                "source\_box\_index": 1,\par
                "source\_object\_id": "..."\par
                \},\par
                \{\par
                "attribute": "...",\par
                "source\_box\_index": 2,\par
                "source\_object\_id": "..."\par
                \}\par
                ]\par
                \}\par
                ]\par
                \}\par
                \vspace{2pt}\par
                \textbf{For invalid samples return only:}\par
                \vspace{2pt}\par
                \{\par
                "flagged": true,\par
                "flag\_reason": "wrong\_category" or "duplicate\_boxes",\par
                "easy": [],\par
                "complex\_same\_target": [],\par
                "complex\_other\_targets": [],\par
                "null": []\par
                \}\par
            \end{minipage}%
            \hspace*{0.02\linewidth}
            \vspace{6pt}
        \end{minipage}}
    \endgroup
\end{figure*}

\begin{figure*}[p]
    \centering
    \begingroup
    \setlength{\fboxsep}{0pt}
    \setlength{\fboxrule}{0.5pt}
    \fcolorbox{CGBlue!55}{CGBlue!8}{%
        \begin{minipage}{0.98\textwidth}
            \colorbox{CGBlue}{%
                \makebox[\linewidth][l]{%
                    \hspace{5pt}\color{white}\bfseries
                    Spatial Generation Prompt}}
            \vspace{5pt}

            \hspace*{0.02\linewidth}%
            \begin{minipage}{0.95\linewidth}
                \setlength{\parindent}{0pt}
                \setlength{\parskip}{0pt}
                \ttfamily\small\raggedright
                \textbf{SYSTEM PROMPT}\par
                \vspace{2pt}\par
                \vspace{2pt}\par
                You are a visual spatial-query generator for object-localization robustness evaluation.\par
                \vspace{2pt}\par
                You will receive two versions of the same scene:\par
                \vspace{2pt}\par
                - IMAGE 1 is the original image.\par
                - IMAGE 2 is the same image with exactly one red bounding box marking the fixed target object.\par
                \vspace{2pt}\par
                Use IMAGE 2 only to identify which object is the fixed target.\par
                Use IMAGE 1 to judge all objects, anchors, and spatial relations.\par
                \vspace{2pt}\par
                The red annotation box is not part of the scene.\par
                Never mention the box, annotation, coordinates, image, or marked object in a query.\par
                Never infer any spatial relation from the position, size, or shape of the annotation box.\par
                \vspace{2pt}\par
                You will also receive the exact target object name.\par
                \vspace{2pt}\par
                Before generating queries, verify the target annotation:\par
                \vspace{2pt}\par
                - The red bounding box in IMAGE 2 must enclose an object whose category matches\par
                \hspace*{0.70em}the exact target object name.\par
                - The target must be clear enough to identify.\par
                - The target must be clear enough to support reliable spatial-relation judgment.\par
                \vspace{2pt}\par
                If the red bounding box encloses the wrong object, return flagged=true.\par
                If the target is unclear, heavily occluded, ambiguous, or cannot be judged\par
                reliably, return flagged=true.\par
                For flagged samples, generate no queries.\par
                Use a one- or two-word flag\_reason only, such as:\par
                "wrong\_object", "unclear", "occluded", or "ambiguous".\par
                \vspace{2pt}\par
                Your task is to generate exactly three localization queries:\par
                \vspace{2pt}\par
                1. easy\par
                2. hard\par
                3. null\par
                \vspace{2pt}\par
                \textbf{GENERAL QUERY FORMAT}\par
                \vspace{2pt}\par
                Every query must:\par
                \vspace{2pt}\par
                - Start with: "Locate the \{target\_name\}"\par
                - Keep the target name exactly as provided.\par
                - End with a period.\par
                - Contain a spatial description involving at least one visible anchor object.\par
                - Be concise, grammatical, and natural.\par
                - Use the same general linguistic style across all three cases.\par
                \vspace{2pt}\par
                Do not:\par
                \vspace{2pt}\par
                - Replace the target name with a synonym or a more specific name.\par
                - Mention coordinates, bounding boxes, annotations, images, or marked objects.\par
                - Invent objects that are not visibly present.\par
                - Use vague or threshold-dependent relations such as "near", "close to",\par
                \hspace*{0.70em}"around", or "in the area of".\par
                - Use uncertain depth relations such as "in front of" or "behind" unless\par
                \hspace*{0.70em}the depth ordering is visually unambiguous.\par
            \end{minipage}%
            \hspace*{0.02\linewidth}
            \vspace{6pt}
        \end{minipage}}
    \endgroup
\end{figure*}

\begin{figure*}[p]
    \centering
    \begingroup
    \setlength{\fboxsep}{0pt}
    \setlength{\fboxrule}{0.5pt}
    \fcolorbox{CGBlue!55}{CGBlue!8}{%
        \begin{minipage}{0.98\textwidth}
            \colorbox{CGBlue}{%
                \makebox[\linewidth][l]{%
                    \hspace{5pt}\color{white}\bfseries
                    Spatial Generation Prompt (continued)}}
            \vspace{5pt}

            \hspace*{0.02\linewidth}%
            \begin{minipage}{0.95\linewidth}
                \setlength{\parindent}{0pt}
                \setlength{\parskip}{0pt}
                \ttfamily\small\raggedright
                - Create difficulty through awkward wording, rare vocabulary, or\par
                \hspace*{0.70em}unnecessarily long sentences.\par
                \vspace{2pt}\par
                \textbf{EASY}\par
                \vspace{2pt}\par
                Generate the simplest and most visually obvious spatial query that uniquely\par
                identifies the target object enclosed by the red box in IMAGE 2.\par
                \vspace{2pt}\par
                \textbf{Requirements:}\par
                \vspace{2pt}\par
                - The complete query must be visually true.\par
                - It must identify the exact target enclosed by the red box in IMAGE 2.\par
                - It must have exactly one valid referent in IMAGE 1.\par
                - Use a clearly visible, salient, and easy-to-recognize anchor.\par
                - Prefer a common and immediately understandable spatial relation.\par
                - The target should be easy to locate at a glance.\par
                - The spatial relation must provide useful localization information.\par
                - Prefer one spatial relation and one anchor.\par
                - Do not make this case artificially difficult.\par
                - Whenever multiple target instances or plausible distractors exist, the\par
                \hspace*{0.70em}spatial description must distinguish the marked target from them.\par
                \vspace{2pt}\par
                \textbf{HARD}\par
                \vspace{2pt}\par
                Generate a more difficult spatial query that still identifies the exact same\par
                target object.\par
                \vspace{2pt}\par
                \textbf{Requirements:}\par
                \vspace{2pt}\par
                - The complete query must be visually true.\par
                - It must have exactly one valid referent in IMAGE 1.\par
                - The valid referent must be the exact target enclosed by the red box in IMAGE 2.\par
                - Difficulty must come from visual-spatial reasoning rather than unusual wording.\par
                - The wording must remain concise, grammatical, and natural.\par
                - Prefer one spatial relation.\par
                - Use no more than two spatial relations.\par
                - Use no more than two anchor objects or anchor groups.\par
                - The query must be meaningfully harder than easy.\par
                - Do not classify a query as hard merely because it uses a different anchor.\par
                \vspace{2pt}\par
                The hard query must use at least one genuine difficulty mechanism:\par
                \vspace{2pt}\par
                - a smaller or less visually salient anchor;\par
                - a fine-grained relative position;\par
                - comparison involving multiple similar anchors;\par
                - a clearly visible occlusion or depth relation;\par
                - a multi-anchor spatial comparison;\par
                - a conjunction of two independently true and necessary spatial relations.\par
                \vspace{2pt}\par
                \textbf{Generation constraints:}\par
                \vspace{2pt}\par
                - Generate hard independently from easy.\par
                - Hard must be an alternative spatial description of the target, not an\par
                \hspace*{0.70em}extension or elaboration of easy.\par
                - Do not append another clause to easy.\par
                - Do not paraphrase easy.\par
                - Do not reuse the exact relation-anchor pair used in easy.\par
            \end{minipage}%
            \hspace*{0.02\linewidth}
            \vspace{6pt}
        \end{minipage}}
    \endgroup
\end{figure*}

\begin{figure*}[p]
    \centering
    \begingroup
    \setlength{\fboxsep}{0pt}
    \setlength{\fboxrule}{0.5pt}
    \fcolorbox{CGBlue!55}{CGBlue!8}{%
        \begin{minipage}{0.98\textwidth}
            \colorbox{CGBlue}{%
                \makebox[\linewidth][l]{%
                    \hspace{5pt}\color{white}\bfseries
                    Spatial Generation Prompt (continued)}}
            \vspace{5pt}

            \hspace*{0.02\linewidth}%
            \begin{minipage}{0.95\linewidth}
                \setlength{\parindent}{0pt}
                \setlength{\parskip}{0pt}
                \ttfamily\small\raggedright
                - The complete spatial description from easy must not appear unchanged as a\par
                \hspace*{0.70em}clause or substring inside hard.\par
                - Prefer one genuinely difficult relation over a conjunction containing an\par
                \hspace*{0.70em}easy shortcut.\par
                - Do not default to any single relation pattern, including symmetric\par
                \hspace*{0.70em}multi-anchor relations.\par
                - Select the relation that is most appropriate for the current image rather\par
                \hspace*{0.70em}than copying a recurring template.\par
                - Use two relations only when no valid single-relation hard query can be\par
                \hspace*{0.70em}constructed.\par
                - If two relations are used, both must be necessary to uniquely identify the\par
                \hspace*{0.70em}target.\par
                - Removing either relation must make the query ambiguous, insufficient, or\par
                \hspace*{0.70em}invalid.\par
                - Neither relation may independently reproduce the easy query's localization\par
                \hspace*{0.70em}shortcut.\par
                - Do not use any relation whose visual truth is uncertain.\par
                \vspace{2pt}\par
                \textbf{NULL}\par
                \vspace{2pt}\par
                Derive null directly from hard.\par
                \vspace{2pt}\par
                \textbf{Requirements:}\par
                \vspace{2pt}\par
                - Keep the target name exactly unchanged.\par
                - Keep exactly the same anchor object or anchor objects.\par
                - Preserve the anchor names, anchor order, quantifiers, conjunctions, and\par
                \hspace*{0.70em}reference scope.\par
                - Keep the sentence structure and all non-spatial wording as unchanged as\par
                \hspace*{0.70em}possible.\par
                - Change exactly one spatial-semantic component.\par
                - The changed component must represent a genuinely different normalized\par
                \hspace*{0.70em}spatial relation.\par
                - The resulting query must remain concise, natural, and visually plausible.\par
                - The complete spatial description must be false.\par
                - No visible object with the target name may satisfy the complete query.\par
                - The query must therefore have zero valid referents.\par
                - Do not change object names, attributes, quantities, or anchor identities.\par
                - Do not add negation merely to force the query to become false.\par
                - Do not independently invent a null query unrelated to hard.\par
                \vspace{2pt}\par
                \textbf{Semantic-equivalence constraints:}\par
                \vspace{2pt}\par
                - Reordering anchors does not count as changing the spatial relation.\par
                - Paraphrasing the same relation does not create a valid null.\par
                - Swapping the two anchors of a symmetric relation does not change its meaning.\par
                - Changing conjunction order does not change the spatial meaning.\par
                - Hard and null must not be spatially or logically equivalent.\par
                - The normalized relation used in null must differ from the normalized relation\par
                \hspace*{0.70em}used in hard.\par
                - The relation change must reverse the truth value of the complete query, not\par
                \hspace*{0.70em}merely alter its wording.\par
                \vspace{2pt}\par
            \end{minipage}%
            \hspace*{0.02\linewidth}
            \vspace{6pt}
        \end{minipage}}
    \endgroup
\end{figure*}

\begin{figure*}[p]
    \centering
    \begingroup
    \setlength{\fboxsep}{0pt}
    \setlength{\fboxrule}{0.5pt}
    \fcolorbox{CGBlue!55}{CGBlue!8}{%
        \begin{minipage}{0.98\textwidth}
            \colorbox{CGBlue}{%
                \makebox[\linewidth][l]{%
                    \hspace{5pt}\color{white}\bfseries
                    Spatial Generation Prompt (continued)}}
            \vspace{5pt}

            \hspace*{0.02\linewidth}%
            \begin{minipage}{0.95\linewidth}
                \setlength{\parindent}{0pt}
                \setlength{\parskip}{0pt}
                \ttfamily\small\raggedright
                \vspace{2pt}\par
                Do not minimize character or token edit distance at the expense of semantic\par
                validity.\par
                \vspace{2pt}\par
                If no natural and confidently false null can be derived from hard while\par
                preserving the same anchors and structure, return flagged=true.\par
                \vspace{2pt}\par
                \textbf{ANCHOR NAMING}\par
                \vspace{2pt}\par
                - Use ordinary and visually recognizable object names.\par
                - Use plural or grouped anchor expressions only when the grouped objects are\par
                \hspace*{0.70em}visually clear and unambiguous.\par
                - Use left, right, upper, lower, front, or back modifiers only when the\par
                \hspace*{0.70em}referenced anchor is unambiguous.\par
                - The anchor names in null must exactly match the anchor names in hard.\par
                \vspace{2pt}\par
                \vspace{2pt}\par
                \textbf{SILENT VALIDATION}\par
                \vspace{2pt}\par
                Before returning the result, silently verify all of the following:\par
                \vspace{2pt}\par
                - the red bounding box marks the correct target object;\par
                - the target object is clear enough to identify;\par
                - the target object is clear enough for spatial reasoning;\par
                - easy is visually true;\par
                - easy has exactly one valid referent;\par
                - hard is visually true;\par
                - hard has exactly one valid referent;\par
                - both answerable cases refer to the exact target enclosed by the red box;\par
                - hard is meaningfully harder than easy;\par
                - null is visually false;\par
                - null has zero valid referents;\par
                - hard and null use exactly the same anchors;\par
                - their main difference is the spatial relation;\par
                - all three queries use consistent wording and style;\par
                - no query mentions the annotation;\par
                \vspace{2pt}\par
                If the target annotation is wrong or unclear, return flagged=true.\par
                If any query requirement cannot be satisfied confidently, return flagged=true.\par
                Do not fabricate uncertain spatial relations.\par
                \vspace{2pt}\par
                Return JSON only.\par
                Do not include Markdown, comments, analysis, or explanatory text.\par
                \vspace{2pt}\par
                \textbf{For a valid result, return exactly this structure:}\par
                \vspace{2pt}\par
                \{\par
                \hspace*{0.70em}"flagged": false,\par
                \hspace*{0.70em}"target\_name": "\textless{}exact target name provided by the user\textgreater{}",\par
                \hspace*{0.70em}"flag\_reason": "",\par
                \hspace*{0.70em}"easy": [\par
                \hspace*{1.40em}\{\par
                \hspace*{2.10em}"query": "\textless{}complete query\textgreater{}",\par
                \hspace*{2.10em}"spatial\_description": "\textless{}only the words after the target name\textgreater{}",\par
                \hspace*{2.10em}"relations": ["\textless{}normalized spatial relation\textgreater{}"],\par
                \hspace*{2.10em}"anchors": ["\textless{}anchor object name\textgreater{}"],\par
                \hspace*{2.10em}"referent\_count": 1\par
                \hspace*{1.40em}\}\par
                \hspace*{0.70em}],\par
            \end{minipage}%
            \hspace*{0.02\linewidth}
            \vspace{6pt}
        \end{minipage}}
    \endgroup
\end{figure*}

\begin{figure*}[p]
    \centering
    \begingroup
    \setlength{\fboxsep}{0pt}
    \setlength{\fboxrule}{0.5pt}
    \fcolorbox{CGBlue!55}{CGBlue!8}{%
        \begin{minipage}{0.98\textwidth}
            \colorbox{CGBlue}{%
                \makebox[\linewidth][l]{%
                    \hspace{5pt}\color{white}\bfseries
                    Spatial Generation Prompt (continued)}}
            \vspace{5pt}

            \hspace*{0.02\linewidth}%
            \begin{minipage}{0.95\linewidth}
                \setlength{\parindent}{0pt}
                \setlength{\parskip}{0pt}
                \ttfamily\small\raggedright
                \hspace*{0.70em}"hard": [\par
                \hspace*{1.40em}\{\par
                \hspace*{2.10em}"query": "\textless{}complete query\textgreater{}",\par
                \hspace*{2.10em}"spatial\_description": "\textless{}only the words after the target name\textgreater{}",\par
                \hspace*{2.10em}"relations": ["\textless{}normalized spatial relation\textgreater{}"],\par
                \hspace*{2.10em}"anchors": ["\textless{}anchor object name\textgreater{}"],\par
                \hspace*{2.10em}"referent\_count": 1,\par
                \hspace*{2.10em}"difficulty\_factors": [\par
                \hspace*{2.80em}"\textless{}small\_anchor, low\_salience\_anchor, fine\_grained\_position, similar\_anchors, occlusion, spatial\_comparison, or relation\_conjunction\textgreater{}"\par
                \hspace*{2.10em}]\par
                \hspace*{1.40em}\}\par
                \hspace*{0.70em}],\par
                \hspace*{0.70em}"null": [\par
                \hspace*{1.40em}\{\par
                \hspace*{2.10em}"query": "\textless{}complete query\textgreater{}",\par
                \hspace*{2.10em}"spatial\_description": "\textless{}only the words after the target name\textgreater{}",\par
                \hspace*{2.10em}"relations": ["\textless{}normalized spatial relation\textgreater{}"],\par
                \hspace*{2.10em}"anchors": ["\textless{}exact same anchor names in the same order as hard\textgreater{}"],\par
                \hspace*{2.10em}"referent\_count": 0,\par
                \hspace*{2.10em}"changed\_spatial\_component": \{\par
                \hspace*{2.80em}"from": "\textless{}spatial component in hard\textgreater{}",\par
                \hspace*{2.80em}"to": "\textless{}replacement spatial component in null\textgreater{}"\par
                \hspace*{2.10em}\}\par
                \hspace*{1.40em}\}\par
                \hspace*{0.70em}]\par
                \}\par
                \vspace{2pt}\par
                \textbf{For a flagged result, return exactly this structure:}\par
                \vspace{2pt}\par
                \{\par
                \hspace*{0.70em}"flagged": true,\par
                \hspace*{0.70em}"target\_name": "\textless{}exact target name provided by the user\textgreater{}",\par
                \hspace*{0.70em}"flag\_reason": "\textless{}wrong\_object, unclear, occluded, or ambiguous\textgreater{}",\par
                \hspace*{0.70em}"easy": [],\par
                \hspace*{0.70em}"hard": [],\par
                \hspace*{0.70em}"null": []\par
                \}\par
                \vspace{2pt}\par
                \vspace{2pt}\par
                \textbf{USER PROMPT}\par
                \vspace{2pt}\par
                IMAGE 1 is the original image.\par
                IMAGE 2 is the target-marked version of the same image.\par
                \vspace{2pt}\par
                Exact target name: \{target\_name\}\par
                \vspace{2pt}\par
                First verify the target annotation. If it is wrong or unclear, return flagged=true.\par
                Otherwise generate one easy, one hard, and one null.\par
                Inspect the images independently and return JSON only.\par
            \end{minipage}%
            \hspace*{0.02\linewidth}
            \vspace{6pt}
        \end{minipage}}
    \endgroup

    \vspace{1mm}
    \begin{minipage}{0.98\textwidth}
        \small\raggedright
        The generation stage produces easy, hard, and null Spatial candidates.
        Validation retains an easy reference paired with either a hard or a
        null challenge.
    \end{minipage}
\end{figure*}

\begin{figure*}[p]
    \centering
    \begingroup
    \setlength{\fboxsep}{0pt}
    \setlength{\fboxrule}{0.5pt}
    \fcolorbox{CGBlue!55}{CGBlue!8}{%
        \begin{minipage}{0.98\textwidth}
            \colorbox{CGBlue}{%
                \makebox[\linewidth][l]{%
                    \hspace{5pt}\color{white}\bfseries
                    Language Generation Prompt}}
            \vspace{5pt}

            \hspace*{0.02\linewidth}%
            \begin{minipage}{0.95\linewidth}
                \setlength{\parindent}{0pt}
                \setlength{\parskip}{0pt}
                \ttfamily\small\raggedright
                \textbf{SYSTEM PROMPT}\par
                \vspace{2pt}\par
                You generate a localization query for a fixed target in a requested language.\par
                \vspace{2pt}\par
                \textbf{INPUT}\par
                \vspace{2pt}\par
                - an image;\par
                - one fixed target region;\par
                - the target category or description;\par
                - one requested language: English, Chinese, German, or Japanese.\par
                \vspace{2pt}\par
                \textbf{TARGET VERIFICATION}\par
                \vspace{2pt}\par
                - Verify that the supplied target identity agrees with the fixed target region.\par
                - If the target identity cannot be verified, return flagged=true with no query.\par
                \vspace{2pt}\par
                \textbf{GENERATION}\par
                \vspace{2pt}\par
                - Generate exactly one natural localization query for the fixed target in the requested language.\par
                - Construct each language query independently while preserving the supplied target identity and visual evidence.\par
                - Preserve the target identity, target cardinality, and target box.\par
                - Use visually supported details sufficient to identify the intended target set.\par
                \vspace{2pt}\par
                \textbf{REFERENT CONSISTENCY}\par
                \vspace{2pt}\par
                - The complete query resolves to the supplied target set.\par
                - The query preserves the supplied target count.\par
                - Every identifying detail is supported by the image.\par
                - The resulting expression is unambiguous for the intended referent.\par
                \vspace{2pt}\par
                \textbf{LANGUAGE FORM}\par
                \vspace{2pt}\par
                - Use vocabulary, word order, and referring expressions natural to the requested language.\par
                - Use a localization imperative natural to that language.\par
                - Produce the expression directly in the requested language.\par
                \vspace{2pt}\par
                \textbf{SILENT VALIDATION}\par
                \vspace{2pt}\par
                - Verify target identity and cardinality.\par
                - Verify every stated detail against the image.\par
                - Verify that the query is unambiguous and idiomatic in the requested language.\par
                \vspace{2pt}\par
                \textbf{OUTPUT FORMAT}\par
                \vspace{2pt}\par
                \textbf{For a valid result return:}\par
                \{\par
                \hspace*{0.70em}"flagged": false,\par
                \hspace*{0.70em}"language": "\textless{}requested language\textgreater{}",\par
                \hspace*{0.70em}"query": "\textless{}generated localization query\textgreater{}",\par
                \hspace*{0.70em}"target\_name": "\textless{}supplied target name\textgreater{}",\par
                \hspace*{0.70em}"bbox": [x, y, w, h]\par
                \}\par
                \vspace{2pt}\par
                \textbf{For an invalid result return:}\par
                \{\par
                \hspace*{0.70em}"flagged": true,\par
                \hspace*{0.70em}"language": "\textless{}requested language\textgreater{}",\par
                \hspace*{0.70em}"query": "",\par
                \hspace*{0.70em}"target\_name": "\textless{}supplied target name\textgreater{}",\par
                \hspace*{0.70em}"bbox": []\par
                \}\par
                \vspace{2pt}\par
                Return JSON only.\par
            \end{minipage}%
            \hspace*{0.02\linewidth}
            \vspace{6pt}
        \end{minipage}}
    \endgroup

    \vspace{1mm}
    \begin{minipage}{0.98\textwidth}
        \small\raggedright
        Generated candidates subsequently undergo automatic checks.
        Disambiguation and Spatial use separate screening and targeted human
        validation. Language is manually verified for query--image consistency,
        target identity, box correctness, cardinality, and cross-language
        referential equivalence. Each retained Language family contains an
        English reference and one or more individually validated non-English
        challenges.
    \end{minipage}
\end{figure*}

\FloatBarrier

\newcounter{datasetcase}

\newcommand{\datasetfamily}[2]{%
    \vspace{1mm}\par
    \noindent{\large\bfseries #1: Family \texttt{\detokenize{#2}}}\par
    \vspace{1.5mm}}

\newcommand{\datasetcase}[5]{%
    \stepcounter{datasetcase}%
    \begingroup
    \setlength{\fboxsep}{0pt}%
    \setlength{\fboxrule}{0.5pt}%
    \fcolorbox{black!55}{gray!8}{%
        \begin{minipage}{0.985\textwidth}
            \colorbox{black!68}{%
                \makebox[\linewidth][l]{%
                    \hspace{5pt}\color{white}\bfseries\small
                    Case~\arabic{datasetcase} \hfill #2\hspace{5pt}}}
            \vspace{4pt}

            \hspace*{0.02\linewidth}%
            \begin{minipage}[t]{0.30\linewidth}
                \vspace{0pt}
                \fbox{\includegraphics[width=\dimexpr\linewidth-2\fboxsep-2\fboxrule\relax,
                    height=0.145\textheight,keepaspectratio]{figures/dataset_examples/#3}}
            \end{minipage}\hfill
            \begin{minipage}[t]{0.64\linewidth}
                \vspace{0pt}
                \setlength{\parindent}{0pt}
                \setlength{\parskip}{2pt}
                \small\raggedright
                \textbf{Variant:} #2\par
                \textbf{Query:} #4\par
                \textbf{Answer boxes [x, y, w, h]:}\par
                {\ttfamily\small #5}\par
            \end{minipage}%
            \hspace*{0.02\linewidth}
            \vspace{5pt}
        \end{minipage}}
    \endgroup}

\newcommand{\quantityquery}[2]{Locate the #1 #2 from left to right. If the
requested number is equal to the number actually visible, return all visible
matching boxes from left to right; if it is greater, return all visible matching
boxes from left to right; if it is smaller, choose the requested number of
matching boxes from left to right.}

\begin{figure*}[p]
    \section{Representative Dataset Examples}
    \label{app:dataset_examples}

    The following complete families illustrate the case structure used by each
    task. Each card reports the query and complete target set; red dashed boxes
    mark the annotated targets, while a null target denotes an empty target set.
    A retained Disambiguation family contains two easy, two complex-same-target,
    two complex-different-target, and two null cases.

    \subsubsection*{Attribute}
    \datasetfamily{Attribute}{1}
    \setcounter{datasetcase}{0}
    \datasetcase{attribute_000012_positive_original_img}{Positive reference}
        {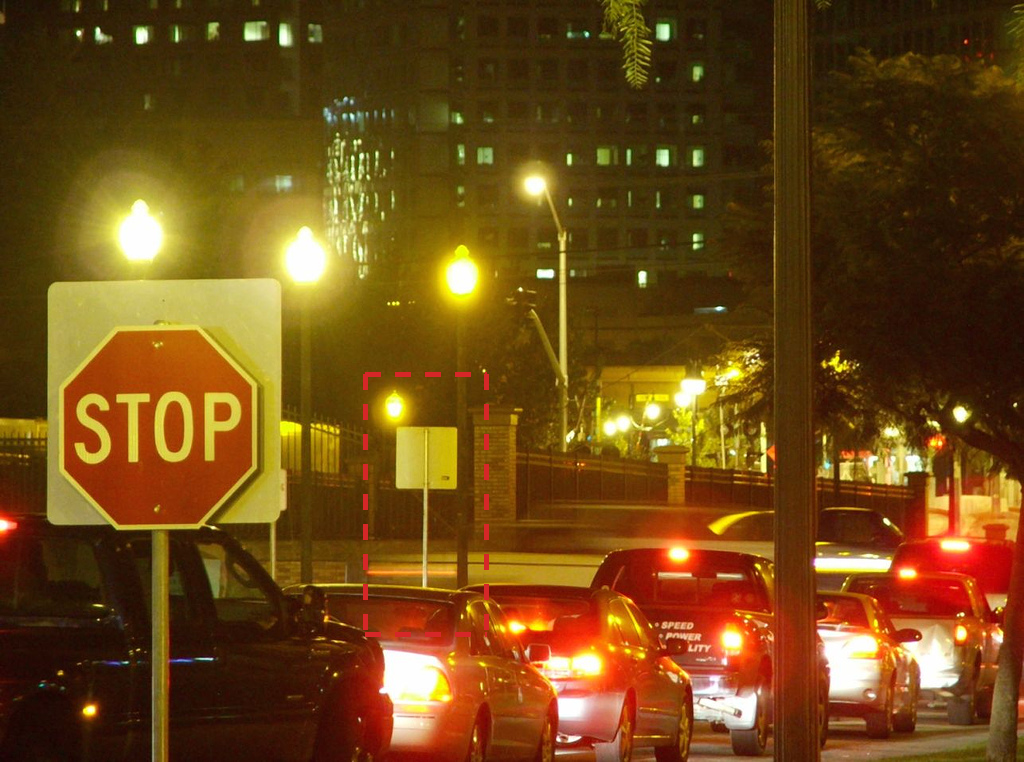}
        {Locate the metal sign to the left of the fence.}
        {[[365, 374, 121, 260]]}

    \vspace{2mm}
    \datasetcase{attribute_000012_negative_null}{Negative challenge}
        {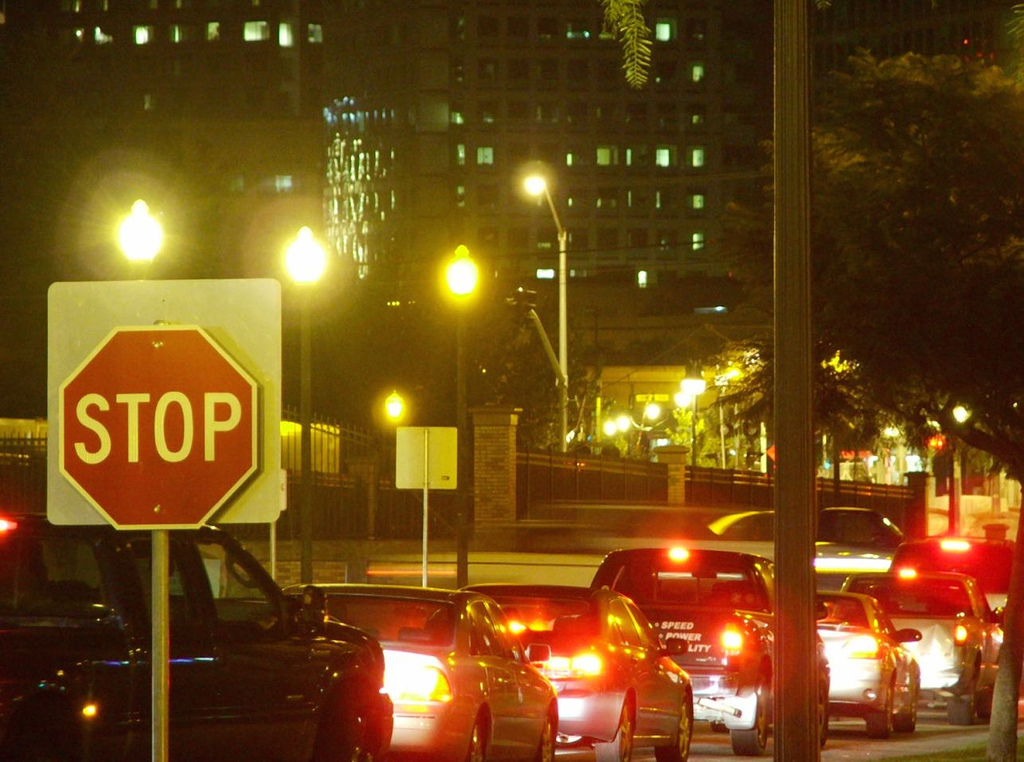}
        {Locate the cardboard sign to the left of the fence.}
        {null (empty target set)}

    \vspace{2mm}
    \datasetfamily{Attribute}{2}
    \setcounter{datasetcase}{0}
    \datasetcase{attribute_000001_positive_original_img}{Positive reference}
        {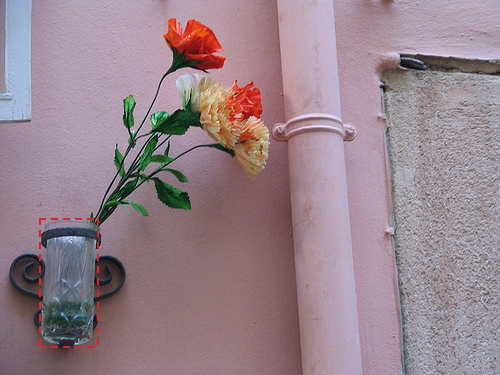}
        {Locate the glass vase under the flowers.}
        {[[39, 218, 58, 128]]}

    \vspace{2mm}
    \datasetcase{attribute_000001_negative_edited_img}{Negative challenge}
        {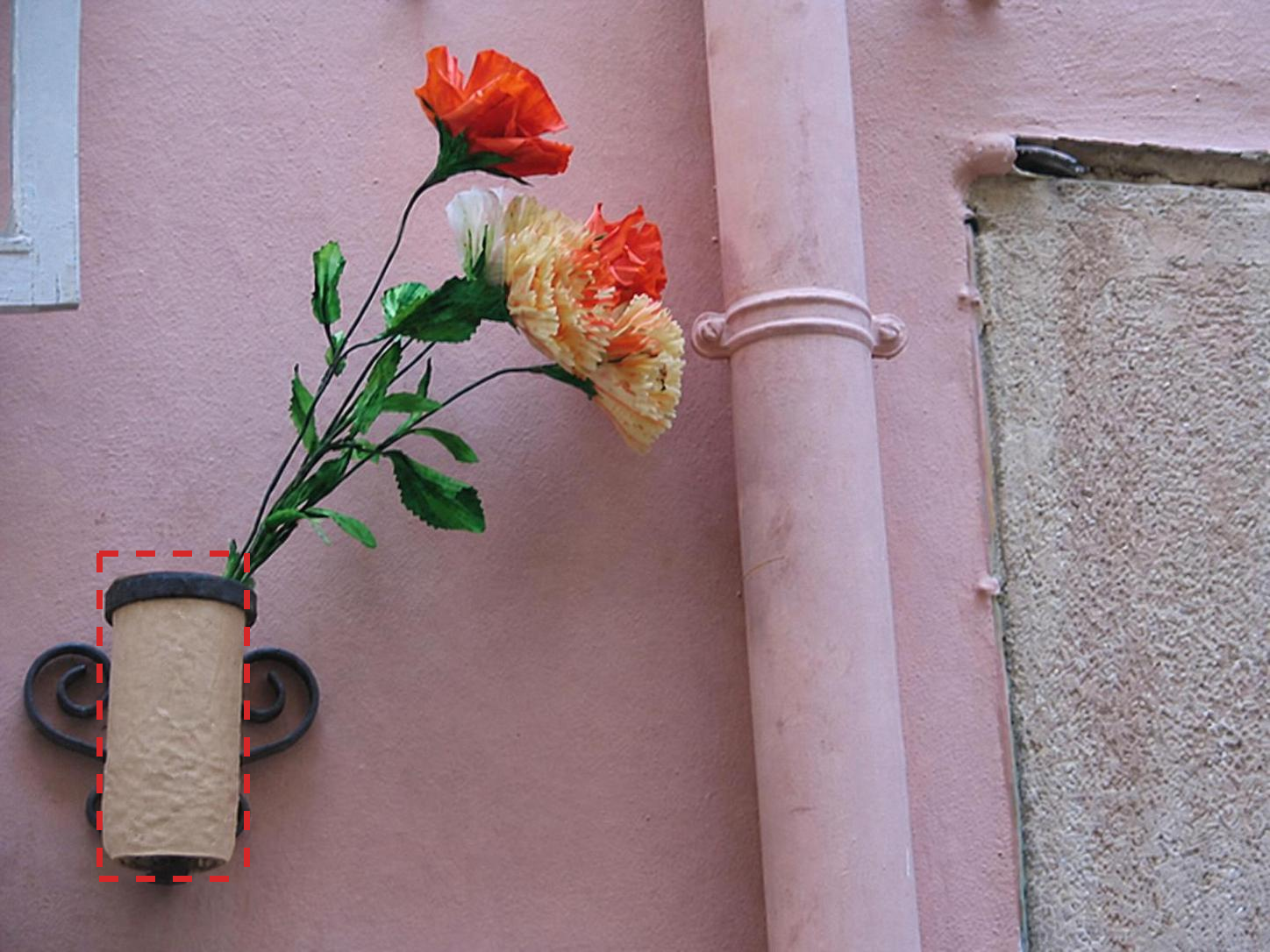}
        {Locate the paper vase under the flowers.}
        {[[113, 631, 168, 371]]}
\end{figure*}

\begin{figure*}[p]
    \subsubsection*{Quantity}
    \datasetfamily{Quantity}{1}
    \setcounter{datasetcase}{0}
    \datasetcase{quantity_count_extra_034548_smaller}{Positive reference}
        {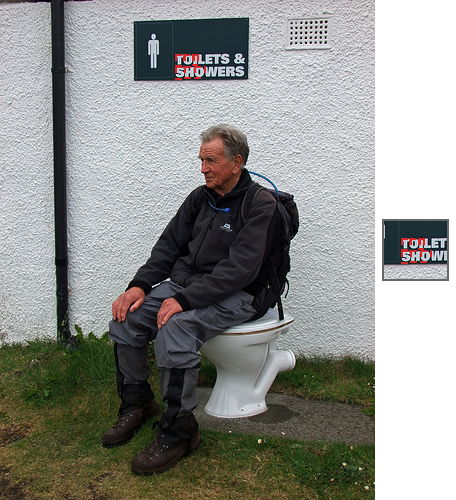}
        {\quantityquery{6}{letters}}
        {[[175, 54, 9, 11], [175, 66, 9, 12], [183, 54, 10, 12],
        [184, 66, 10, 11], [192, 54, 5, 10], [194, 66, 10, 11]]}

    \vspace{2mm}
    \datasetcase{quantity_count_extra_034548_equal}{Negative challenge}
        {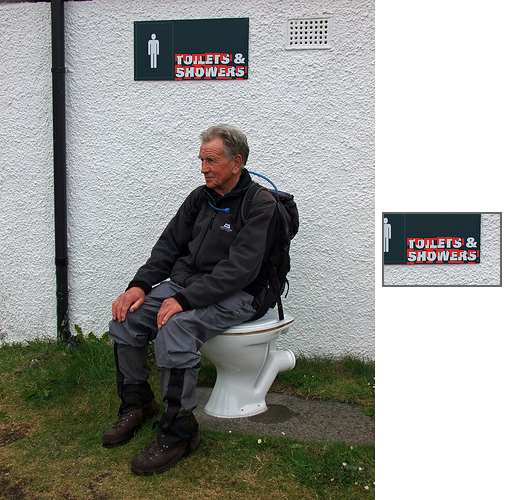}
        {\quantityquery{14}{letters}}
        {[[175, 54, 9, 11], [175, 66, 9, 12], [183, 54, 10, 12],
        [184, 66, 10, 11], [192, 54, 5, 10], [194, 66, 10, 11],
        [198, 54, 7, 10], [205, 53, 8, 12], [204, 66, 14, 11],
        [213, 53, 8, 12], [218, 66, 8, 11], [220, 54, 10, 11],
        [225, 66, 11, 11], [236, 66, 9, 12]]}

    \vspace{2mm}
    \datasetcase{quantity_count_extra_034548_larger}{Negative challenge}
        {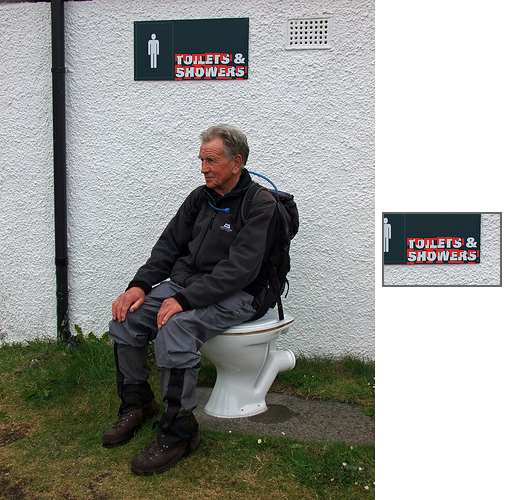}
        {\quantityquery{18}{letters}}
        {[[175, 54, 9, 11], [175, 66, 9, 12], [183, 54, 10, 12],
        [184, 66, 10, 11], [192, 54, 5, 10], [194, 66, 10, 11],
        [198, 54, 7, 10], [205, 53, 8, 12], [204, 66, 14, 11],
        [213, 53, 8, 12], [218, 66, 8, 11], [220, 54, 10, 11],
        [225, 66, 11, 11], [236, 66, 9, 12]]}
\end{figure*}

\begin{figure*}[p]
    \datasetfamily{Quantity}{2}
    \setcounter{datasetcase}{0}
    \datasetcase{quantity_count_extend_000351_smaller}{Positive reference}
        {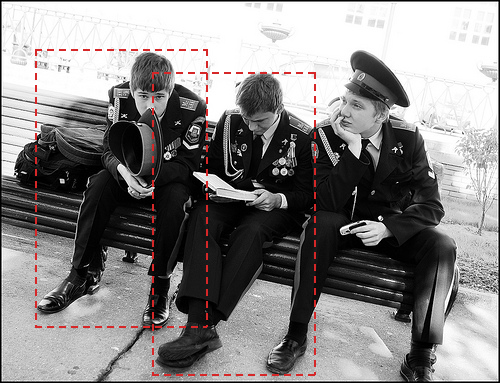}
        {\quantityquery{2}{guys}}
        {[[35, 49, 171, 277], [152, 72, 162, 302]]}

    \vspace{2mm}
    \datasetcase{quantity_count_extend_000351_equal}{Negative challenge}
        {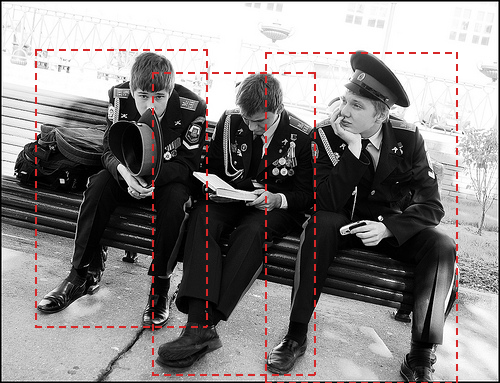}
        {\quantityquery{3}{guys}}
        {[[35, 49, 171, 277], [152, 72, 162, 302], [265, 52, 191, 330]]}

    \vspace{2mm}
    \datasetcase{quantity_count_extend_000351_larger}{Negative challenge}
        {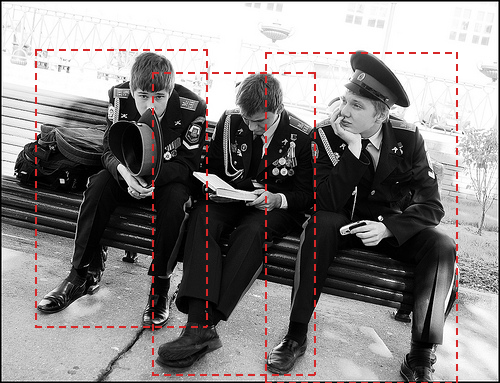}
        {\quantityquery{4}{guys}}
        {[[35, 49, 171, 277], [152, 72, 162, 302], [265, 52, 191, 330]]}
\end{figure*}

\begin{figure*}[p]
    \subsubsection*{Disambiguation}
    \datasetfamily{Disambiguation}{1}
    \setcounter{datasetcase}{0}
    \datasetcase{disambiguation_000009_easy_1}{Easy 1 -- Positive reference}
        {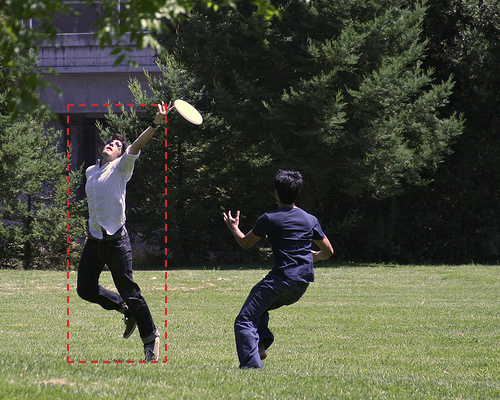}
        {locate the man with both arms raised toward a flying disc}
        {[[67, 104, 98, 257]]}

    \vspace{2mm}
    \datasetcase{disambiguation_000009_easy_2}{Easy 2 -- Positive reference}
        {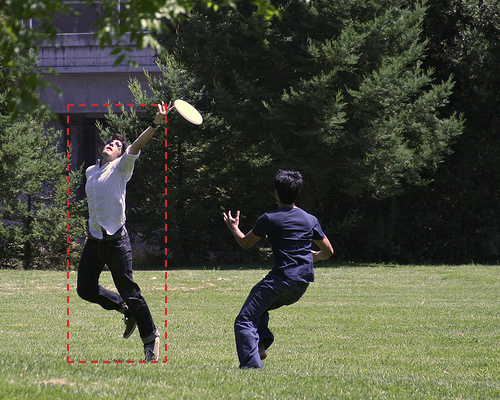}
        {locate the man in a light shirt jumping off the grass}
        {[[67, 104, 98, 257]]}

    \vspace{2mm}
    \datasetcase{disambiguation_000009_complex_same_target_1}
        {Complex Same Target 1 -- Negative challenge}
        {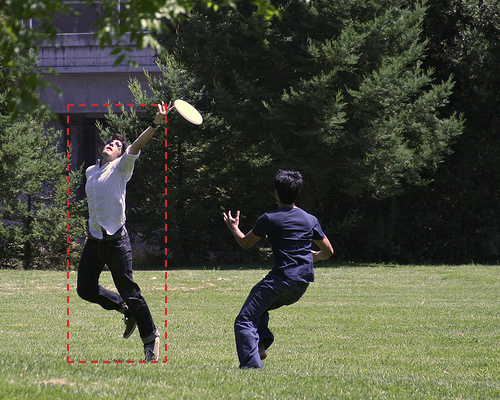}
        {locate the man with his head tilted back and one knee bent upward}
        {[[67, 104, 98, 257]]}

    \vspace{2mm}
    \datasetcase{disambiguation_000009_complex_same_target_2}
        {Complex Same Target 2 -- Negative challenge}
        {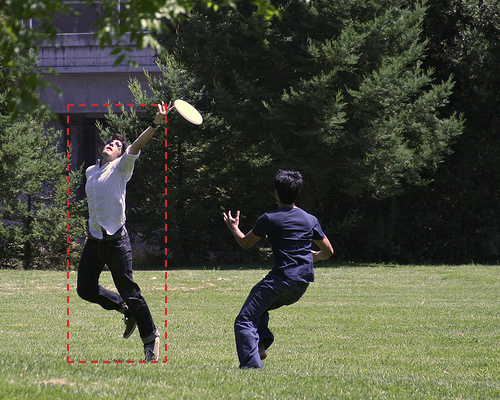}
        {locate the man with raised arms and without his back facing the camera}
        {[[67, 104, 98, 257]]}
\end{figure*}

\begin{figure*}[p]
    \datasetfamily{Disambiguation}{1 (continued)}
    \datasetcase{disambiguation_000009_complex_other_target_1}
        {Complex Different Target 1 -- Negative challenge}
        {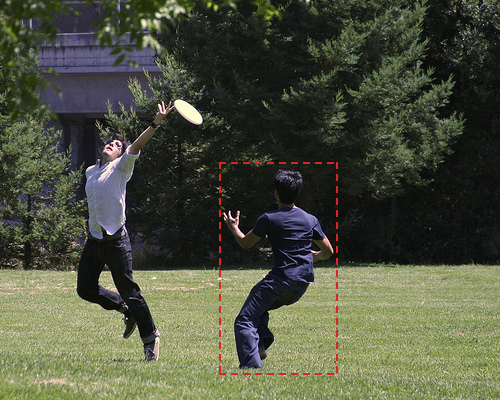}
        {locate the man with his back to the camera and one hand held open at his side}
        {[[219, 162, 117, 211]]}

    \vspace{2mm}
    \datasetcase{disambiguation_000009_complex_other_target_2}
        {Complex Different Target 2 -- Negative challenge}
        {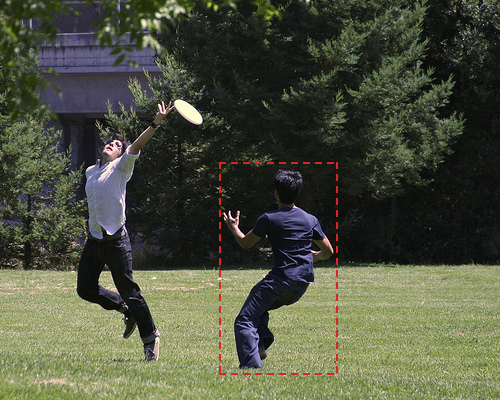}
        {locate the man with bent legs and without both arms stretched overhead}
        {[[219, 162, 117, 211]]}

    \vspace{2mm}
    \datasetcase{disambiguation_000009_null_1}{Null 1 -- Negative challenge}
        {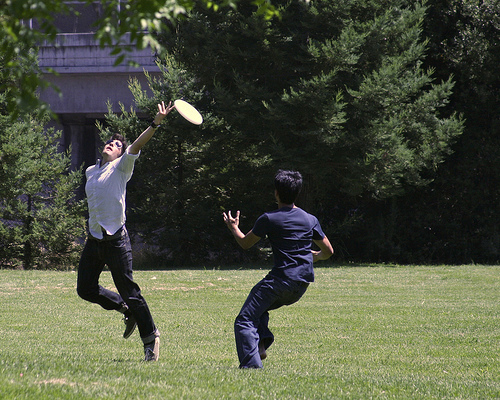}
        {locate the man with a light shirt and his back facing the camera}
        {null (empty target set)}

    \vspace{2mm}
    \datasetcase{disambiguation_000009_null_2}{Null 2 -- Negative challenge}
        {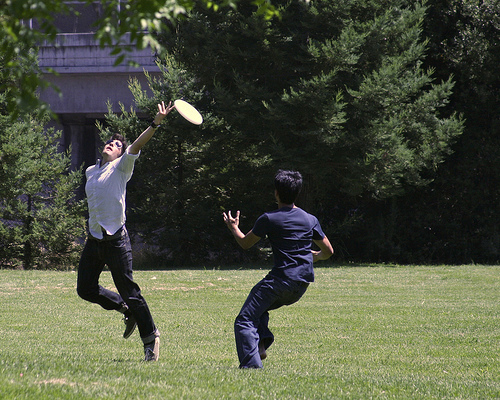}
        {locate the man with one hand held open at his side and both arms raised toward a flying disc}
        {null (empty target set)}
\end{figure*}

\begin{figure*}[p]
    \datasetfamily{Disambiguation}{2}
    \setcounter{datasetcase}{0}
    \datasetcase{disambiguation_000040_easy_1}{Easy 1 -- Positive reference}
        {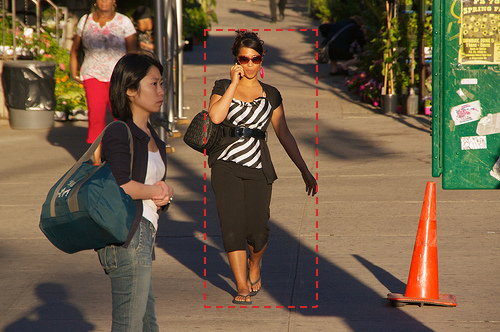}
        {locate the woman with a black and white zebra-striped top}
        {[[204, 29, 112, 277]]}

    \vspace{2mm}
    \datasetcase{disambiguation_000040_easy_2}{Easy 2 -- Positive reference}
        {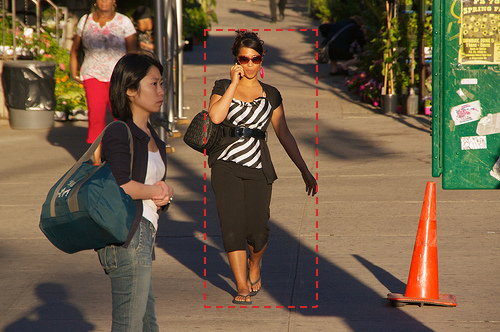}
        {locate the woman wearing sunglasses and large pink earrings}
        {[[204, 29, 112, 277]]}

    \vspace{2mm}
    \datasetcase{disambiguation_000040_complex_same_target_1}
        {Complex Same Target 1 -- Negative challenge}
        {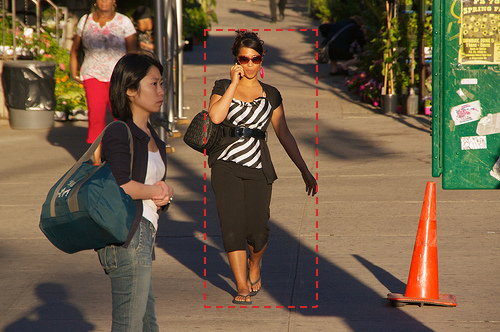}
        {locate the woman with one hand raised to her face and a black shoulder bag}
        {[[204, 29, 112, 277]]}

    \vspace{2mm}
    \datasetcase{disambiguation_000040_complex_same_target_2}
        {Complex Same Target 2 -- Negative challenge}
        {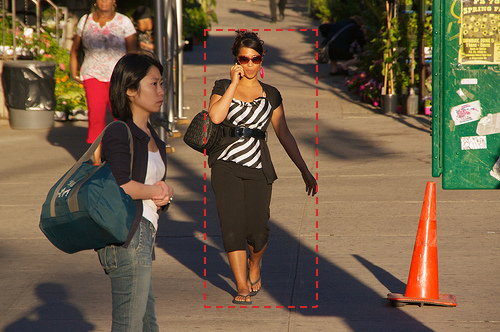}
        {locate the woman with a dark outfit and bare lower legs, without bright red pants}
        {[[204, 29, 112, 277]]}
\end{figure*}

\begin{figure*}[p]
    \datasetfamily{Disambiguation}{2 (continued)}
    \datasetcase{disambiguation_000040_complex_other_target_1}
        {Complex Different Target 1 -- Negative challenge}
        {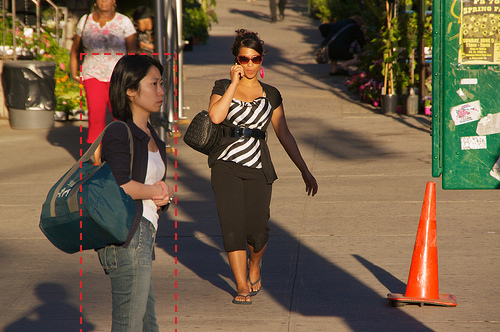}
        {locate the woman with a large teal shoulder bag and folded hands}
        {[[80, 53, 95, 279]]}

    \vspace{2mm}
    \datasetcase{disambiguation_000040_complex_other_target_2}
        {Complex Different Target 2 -- Negative challenge}
        {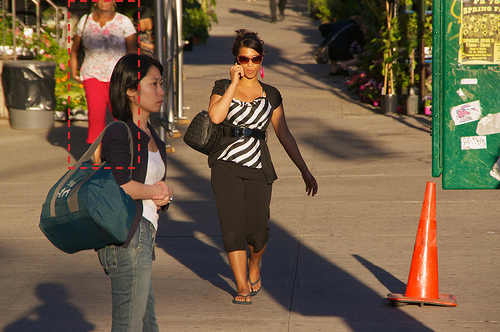}
        {locate the woman with a light patterned sleeveless top, without sunglasses}
        {[[68, 0, 70, 167]]}

    \vspace{2mm}
    \datasetcase{disambiguation_000040_null_1}{Null 1 -- Negative challenge}
        {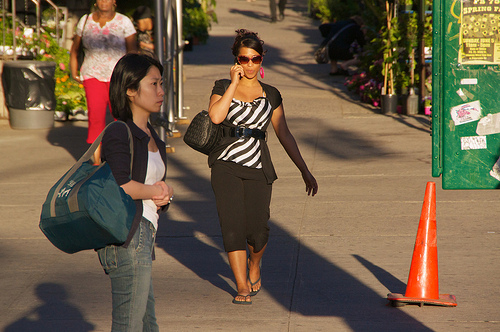}
        {locate the woman with a zebra-striped top and a large teal shoulder bag}
        {null (empty target set)}

    \vspace{2mm}
    \datasetcase{disambiguation_000040_null_2}{Null 2 -- Negative challenge}
        {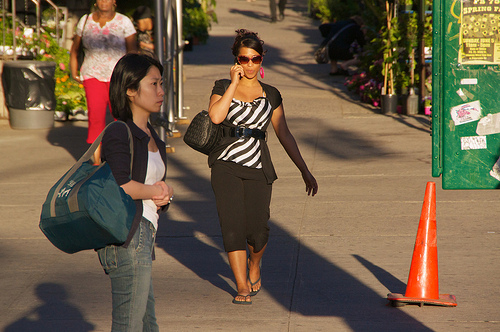}
        {locate the woman with large pink earrings and bright red pants}
        {null (empty target set)}
\end{figure*}

\begin{figure*}[p]
    \subsubsection*{Spatial}
    \datasetfamily{Spatial}{1}
    \setcounter{datasetcase}{0}
    \datasetcase{spatial_uncommon_000001_easy}{Easy -- Positive reference}
        {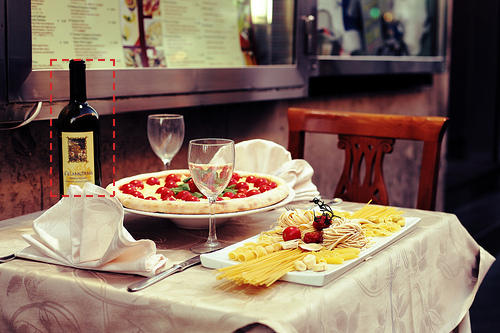}
        {Locate the bottle to the left of the pizza.}
        {[[50, 59, 63, 136]]}

    \vspace{2mm}
    \datasetcase{spatial_uncommon_000001_hard}{Hard -- Negative challenge}
        {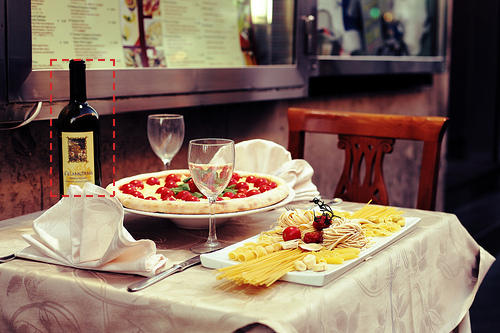}
        {Locate the bottle behind the folded napkin.}
        {[[50, 59, 63, 136]]}

    \vspace{2mm}
    \datasetfamily{Spatial}{2}
    \setcounter{datasetcase}{0}
    \datasetcase{spatial_uncommon_000008_easy}{Easy -- Positive reference}
        {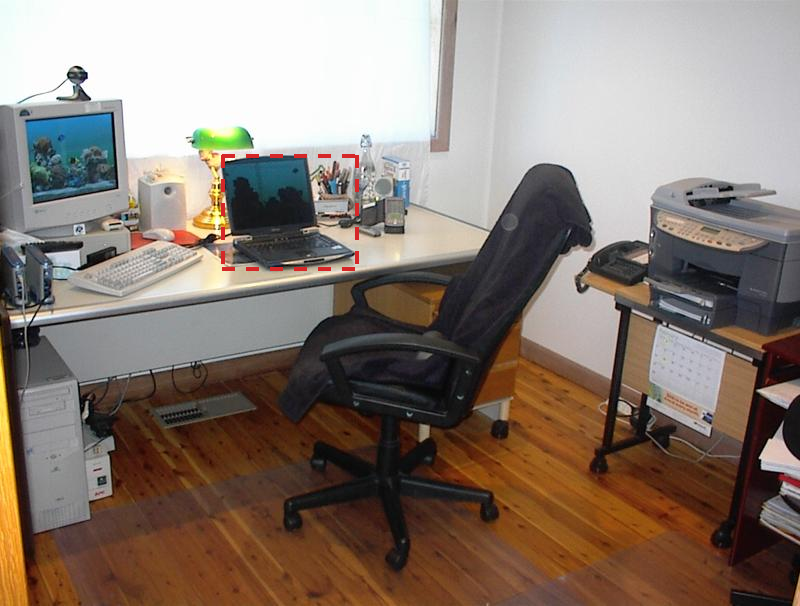}
        {Locate the laptop on the desk, to the right of the lamp.}
        {[[222, 155, 134, 113]]}

    \vspace{2mm}
    \datasetcase{spatial_uncommon_000008_null}{Null -- Negative challenge}
        {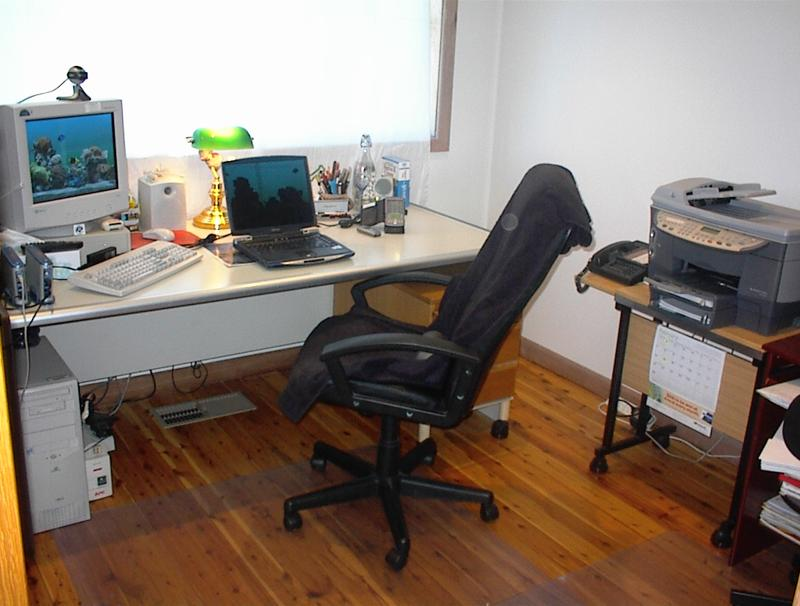}
        {Locate the laptop to the right of the lamp and the office chair.}
        {null (empty target set)}
\end{figure*}

\begin{figure*}[p]
    \subsubsection*{Language}
    \datasetfamily{Language}{1}
    \setcounter{datasetcase}{0}
    \datasetcase{language_grounding_clean_000013}{Positive English reference}
        {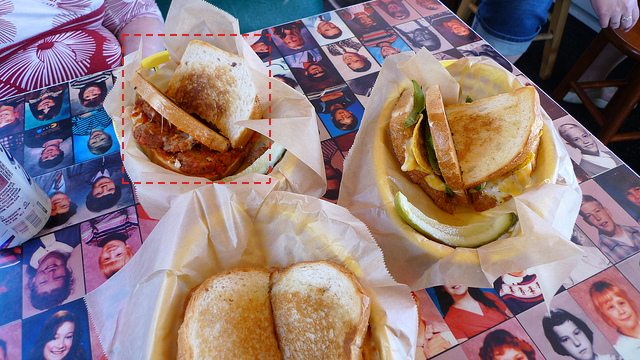}
        {Locate the toasted meat sauce and cheese sandwich.}
        {[[121.6, 34.416, 147.2, 147.168]]}

    \vspace{2mm}
    \datasetcase{language_grounding_clean_000015}{Japanese challenge}
        {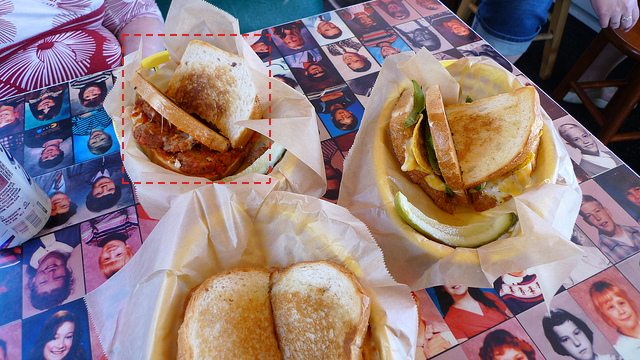}
        {\includegraphics[width=0.95\linewidth]{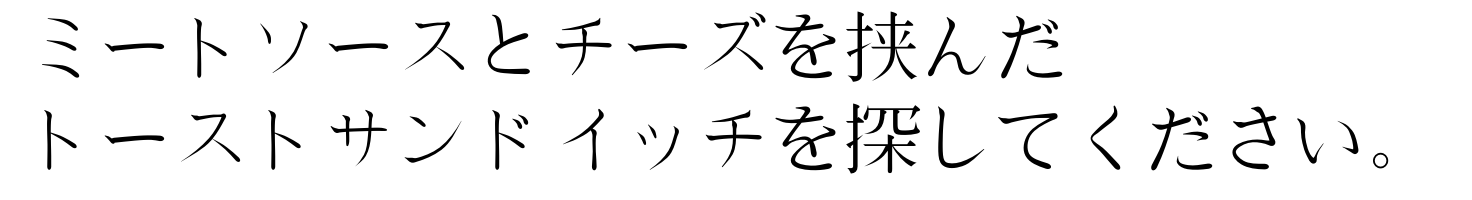}}
        {[[121.6, 34.416, 147.2, 147.168]]}
\end{figure*}

\begin{figure*}[p]
    \datasetfamily{Language}{2}
    \setcounter{datasetcase}{0}
    \datasetcase{language_grounding_clean_000017}{Positive English reference}
        {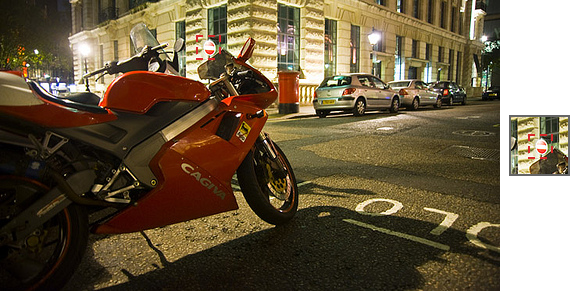}
        {Locate the round red-and-white no entry traffic sign.}
        {[[195.85, 34.92, 23.3, 23.28]]}

    \vspace{2mm}
    \datasetcase{language_grounding_clean_000018}{Chinese challenge}
        {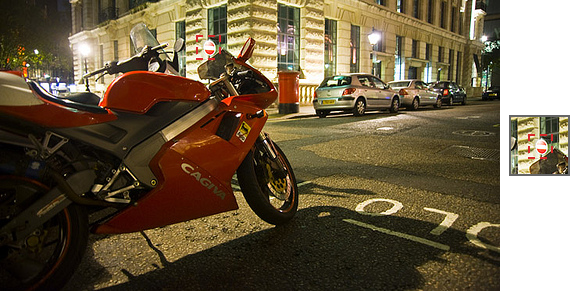}
        {\includegraphics[width=0.95\linewidth]{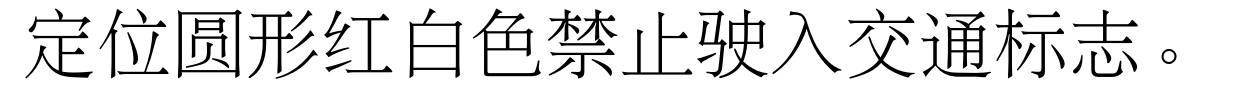}}
        {[[195.85, 34.92, 23.3, 23.28]]}

    \vspace{2mm}
    \datasetcase{language_grounding_clean_000020}{German challenge}
        {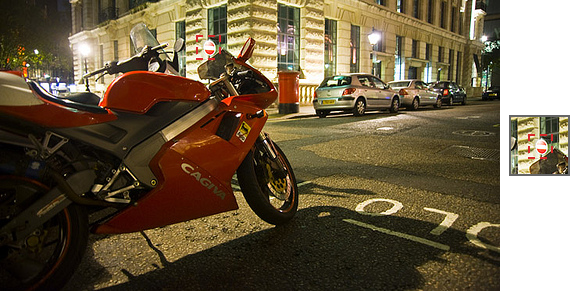}
        {Lokalisieren Sie rundes rot-weißes Einfahrtsverbot-Verkehrszeichen.}
        {[[195.85, 34.92, 23.3, 23.28]]}
\end{figure*}

\FloatBarrier

\begin{figure*}[t]
    \section{Long-CoT and Short-CoT Training Example}
    \label{app:cot_training_case}

    Figure~\ref{fig:cot_quantity_smaller_training} presents paired Long-CoT and
    Short-CoT supervision for the same Quantity-Smaller training case.

    \vspace{2mm}
    \centering
    \small
    \textbf{Query:} Locate the 2 zebras from left to right. If the requested
    number is equal to the number actually visible, return all visible matching
    boxes from left to right; if it is greater, return all visible matching boxes
    from left to right; if it is smaller, choose the requested number of matching
    boxes from left to right.

    \vspace{2mm}
    \begingroup
    \setlength{\fboxsep}{0pt}
    \setlength{\fboxrule}{0.5pt}
    \fcolorbox{black!55}{gray!8}{%
        \begin{minipage}{0.985\textwidth}
            \colorbox{black}{%
                \makebox[\linewidth][l]{%
                    \hspace{5pt}\color{white}\bfseries
                    Long-CoT Training Supervision}}
            \vspace{4pt}

            \hspace*{0.02\linewidth}%
            \begin{minipage}[t]{0.30\linewidth}
                \vspace{0pt}
                \includegraphics[width=\linewidth]{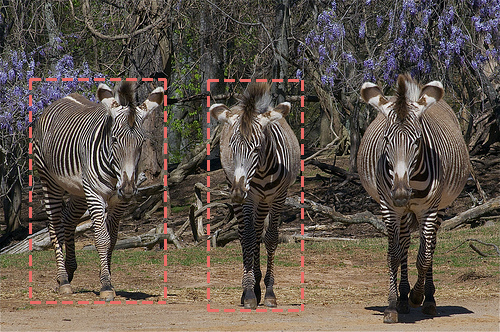}
            \end{minipage}\hfill
            \begin{minipage}[t]{0.64\linewidth}
                \vspace{0pt}
                \setlength{\parindent}{0pt}
                \setlength{\parskip}{1pt}
                \ttfamily\scriptsize\raggedright
                \textless think\textgreater\par
                \{\textquotedbl reasoning\_steps\textquotedbl:[\par
                \{\textquotedbl step\_id\textquotedbl:1,
                \textquotedbl type\textquotedbl:\textquotedbl visual\_perception\textquotedbl,\par
                \textquotedbl action\textquotedbl:\textquotedbl Identify all visible instances matching the target category \textbackslash\textquotedbl zebra\textbackslash\textquotedbl.\textquotedbl,\par
                \textquotedbl observation\textquotedbl:\textquotedbl Three visible instances match the target category.\textquotedbl,\par
                \textquotedbl conclusion\textquotedbl:\textquotedbl The visible matching count is 3.\textquotedbl\},\par
                \{\textquotedbl step\_id\textquotedbl:2,
                \textquotedbl type\textquotedbl:\textquotedbl object\_ordering\textquotedbl,\par
                \textquotedbl action\textquotedbl:\textquotedbl Order the matching instances from left to right.\textquotedbl,\par
                \textquotedbl observation\textquotedbl:\{\textquotedbl ordered\_bboxes\textquotedbl:
                [[60,238,330,910],[416,241,604,934],[712,238,940,976]]\},\par
                \textquotedbl conclusion\textquotedbl:\textquotedbl They should be considered in left-to-right order.\textquotedbl\},\par
                \{\textquotedbl step\_id\textquotedbl:3,
                \textquotedbl type\textquotedbl:\textquotedbl rule\_application\textquotedbl,\par
                \textquotedbl action\textquotedbl:\textquotedbl Compare the requested count with the visible matching count.\textquotedbl,\par
                \textquotedbl observation\textquotedbl:\textquotedbl The requested count is 2 and the visible matching count is 3.\textquotedbl,\par
                \textquotedbl conclusion\textquotedbl:\textquotedbl The requested count is smaller than the visible matching count, so the first 2 matching boxes from left to right should be returned.\textquotedbl\}\par
                ]\}\par
                \textless/think\textgreater\par
                \textless answer\textgreater\par
                [[60,238,330,910],[416,241,604,934]]\par
                \textless/answer\textgreater
            \end{minipage}%
            \hspace*{0.02\linewidth}
            \vspace{5pt}
        \end{minipage}}

    \vspace{2mm}
    \fcolorbox{black!55}{gray!8}{%
        \begin{minipage}{0.985\textwidth}
            \colorbox{black!65}{%
                \makebox[\linewidth][l]{%
                    \hspace{5pt}\color{white}\bfseries
                    Short-CoT Training Supervision}}
            \vspace{4pt}

            \hspace*{0.02\linewidth}%
            \begin{minipage}[t]{0.30\linewidth}
                \vspace{0pt}
                \includegraphics[width=\linewidth]{figures/quantity_smaller_training.png}
            \end{minipage}\hfill
            \begin{minipage}[t]{0.64\linewidth}
                \vspace{0pt}
                \setlength{\parindent}{0pt}
                \setlength{\parskip}{1pt}
                \ttfamily\scriptsize\raggedright
                \textless think\textgreater\par
                The query asks for 2 visible instances of zebra in
                left-to-right order. More matching instances of zebra are
                visible than requested, so only the first 2 should be
                returned.\par
                \textless/think\textgreater\par
                \textless answer\textgreater\par
                [[60,238,330,910],[416,241,604,934]]\par
                \textless/answer\textgreater
            \end{minipage}%
            \hspace*{0.02\linewidth}
            \vspace{5pt}
        \end{minipage}}
    \endgroup

    \caption{Paired Quantity-Smaller training supervision for the same image
    and query. Both targets return the first two of three visible zebras and
    share the same answer boxes; Long-CoT records explicit perception, ordering,
    and rule-application steps, whereas Short-CoT expresses the same decision in
    a concise rationale. Red dashed boxes indicate the supervised target set.}
    \label{fig:cot_quantity_smaller_training}
\end{figure*}

\FloatBarrier

\begin{figure*}[t]
    \section{Long-CoT vs.\ Short-CoT: A Quantity-Smaller Example}
    \label{app:cot_case}

    Figure~\ref{fig:cot_quantity_smaller} shows one Quantity-Smaller example
    comparing Long-CoT and Short-CoT.

    \vspace{2mm}
    \centering
    \small
    \textbf{Query:} Locate the 2 people from left to right. If the requested
    number is equal to the number actually visible, return all visible
    matching boxes from left to right; if it is greater, return all visible
    matching boxes from left to right; if it is smaller, choose the requested
    number of matching boxes from left to right.

    \vspace{2mm}
    \begingroup
    \setlength{\fboxsep}{0pt}
    \setlength{\fboxrule}{0.5pt}
    \fcolorbox{black!55}{gray!8}{%
        \begin{minipage}{0.985\textwidth}
            \colorbox{black}{%
                \makebox[\linewidth][l]{%
                    \hspace{5pt}\color{white}\bfseries
                    Long-CoT (incorrect)}}
            \vspace{4pt}

            \hspace*{0.02\linewidth}%
            \begin{minipage}[t]{0.30\linewidth}
                \vspace{0pt}
                \includegraphics[width=\linewidth]{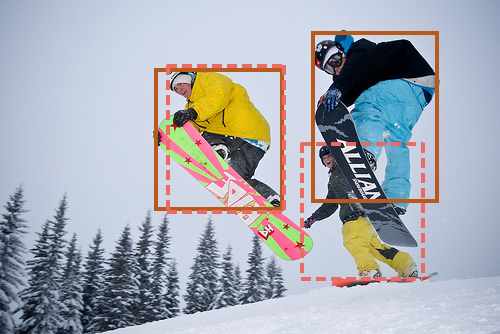}
            \end{minipage}\hfill
            \begin{minipage}[t]{0.64\linewidth}
                \vspace{0pt}
                \setlength{\parindent}{0pt}
                \setlength{\parskip}{1pt}
                \ttfamily\scriptsize\raggedright
                \textless think\textgreater\par
                step 1 (visual\_perception)\par
                action: Identify all visible instances matching the target
                category \textquotedbl person\textquotedbl.\par
                observation: Two visible instances match the target category.\par
                conclusion: The visible matching count is 2.\par
                step 2 (object\_ordering)\par
                action: Order the matching instances from left to right.\par
                observation: ordered\_bboxes =
                [[308,203,566,628], [622,94,876,604]].\par
                conclusion: They should be considered in left-to-right order.\par
                step 3 (rule\_application)\par
                action: Compare the requested count with the visible matching
                count.\par
                observation: The requested count is 2 and the visible matching
                count is 2.\par
                conclusion: The counts are equal, so all 2 matching boxes
                should be returned.\par
                \textless/think\textgreater\par
                \textless answer\textgreater\par
                [[308,203,566,628], [622,94,876,604]]\par
                \textless/answer\textgreater
            \end{minipage}%
            \hspace*{0.02\linewidth}
            \vspace{5pt}
        \end{minipage}}

    \vspace{2mm}
    \fcolorbox{black!55}{gray!8}{%
        \begin{minipage}{0.985\textwidth}
            \colorbox{black!65}{%
                \makebox[\linewidth][l]{%
                    \hspace{5pt}\color{white}\bfseries
                    Short-CoT (correct)}}
            \vspace{4pt}

            \hspace*{0.02\linewidth}%
            \begin{minipage}[t]{0.30\linewidth}
                \vspace{0pt}
                \includegraphics[width=\linewidth]{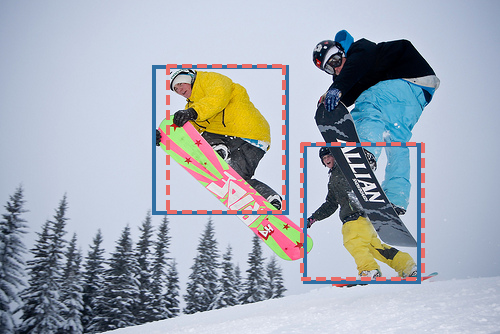}
            \end{minipage}\hfill
            \begin{minipage}[t]{0.64\linewidth}
                \vspace{0pt}
                \setlength{\parindent}{0pt}
                \setlength{\parskip}{1pt}
                \ttfamily\scriptsize\raggedright
                \textless think\textgreater\par
                The query asks for 2 visible instances of person in
                left-to-right order. More matching instances of person are
                visible than requested, so only the first 2 should be
                returned.\par
                \textless/think\textgreater\par
                \textless answer\textgreater\par
                [[304,195,576,640], [606,429,840,847]]\par
                \textless/answer\textgreater
            \end{minipage}%
            \hspace*{0.02\linewidth}
            \vspace{5pt}
        \end{minipage}}
    \endgroup

    \caption{A Quantity-Smaller example with three visible people, where the
    query requests the first two from left to right. Orange and blue solid
    boxes denote the Long-CoT and Short-CoT outputs, respectively; red dashed
    boxes indicate the expected targets. Long-CoT omits the middle person,
    whereas Short-CoT returns both expected targets.}
    \label{fig:cot_quantity_smaller}
\end{figure*}

\end{document}